\documentclass[10pt,twocolumn,letterpaper]{article}
\usepackage[pagenumbers]{cvpr}
\usepackage[T1]{fontenc}
\usepackage{graphicx}
\usepackage{amsmath,amssymb}
\usepackage{booktabs}
\usepackage{algorithm}
\usepackage{algpseudocode}

\usepackage{placeins}

\definecolor{cvprblue}{rgb}{0.21,0.49,0.74}
\usepackage[breaklinks,colorlinks,allcolors=cvprblue]{hyperref}
\newcommand{\mref}[1]{\cref{#1}}
\title{LoopVLN: A Dual-Brain Harness Coupling Reasoning and VLA Execution Loops for Agentic Vision-and-Language Navigation}
\author{%
\parbox{\dimexpr\textwidth-2\tabcolsep\relax}{\centering
\normalsize
Ning Yang$^{1,2}$\quad Ziheng He$^{2,3}$\quad Jianhua Yang$^{2}$\quad Jiabing Yang$^{2,3}$\quad Qisen Ma$^{2,3}$\\[2pt]
Bing Wang$^{4}$\quad Jing Liu$^{5}$\quad Nianfeng Liu$^{5}$\quad Yan Huang$^{2,3,5,*}$\\[5pt]
\small
$^{1}$Nanjing University\quad $^{2}$Institute of Automation, Chinese Academy of Sciences\\
$^{3}$University of the Chinese Academy of Sciences\quad $^{4}$Beihang University\quad $^{5}$FiveAges
}}

\hypersetup{
  pdftitle={LoopVLN: A Dual-Brain Harness Coupling Reasoning and VLA Execution Loops for Agentic Vision-and-Language Navigation},
  pdfauthor={Ning Yang, Ziheng He, Jianhua Yang, Jiabing Yang, Qisen Ma, Bing Wang, Jing Liu, Nianfeng Liu, Yan Huang},
  pdfsubject={Vision-and-Language Navigation},
  pdfkeywords={LoopVLN, vision-and-language navigation, agentic navigation, vision-language-action models}
}
\newif\ifphysicalresultsavailable
\physicalresultsavailabletrue

\makeatletter
\patchcmd{\@maketitle}{\vskip .375in}{\vskip .125in}{}{}
\patchcmd{\@maketitle}{\vspace*{24pt}}{\vspace*{10pt}}{}{}
\patchcmd{\@maketitle}{\vspace*{12pt}}{\vspace*{4pt}}{}{}
\g@addto@macro\@maketitle{\begin{minipage}{\textwidth}
\centering
\includegraphics[width=0.89\linewidth]{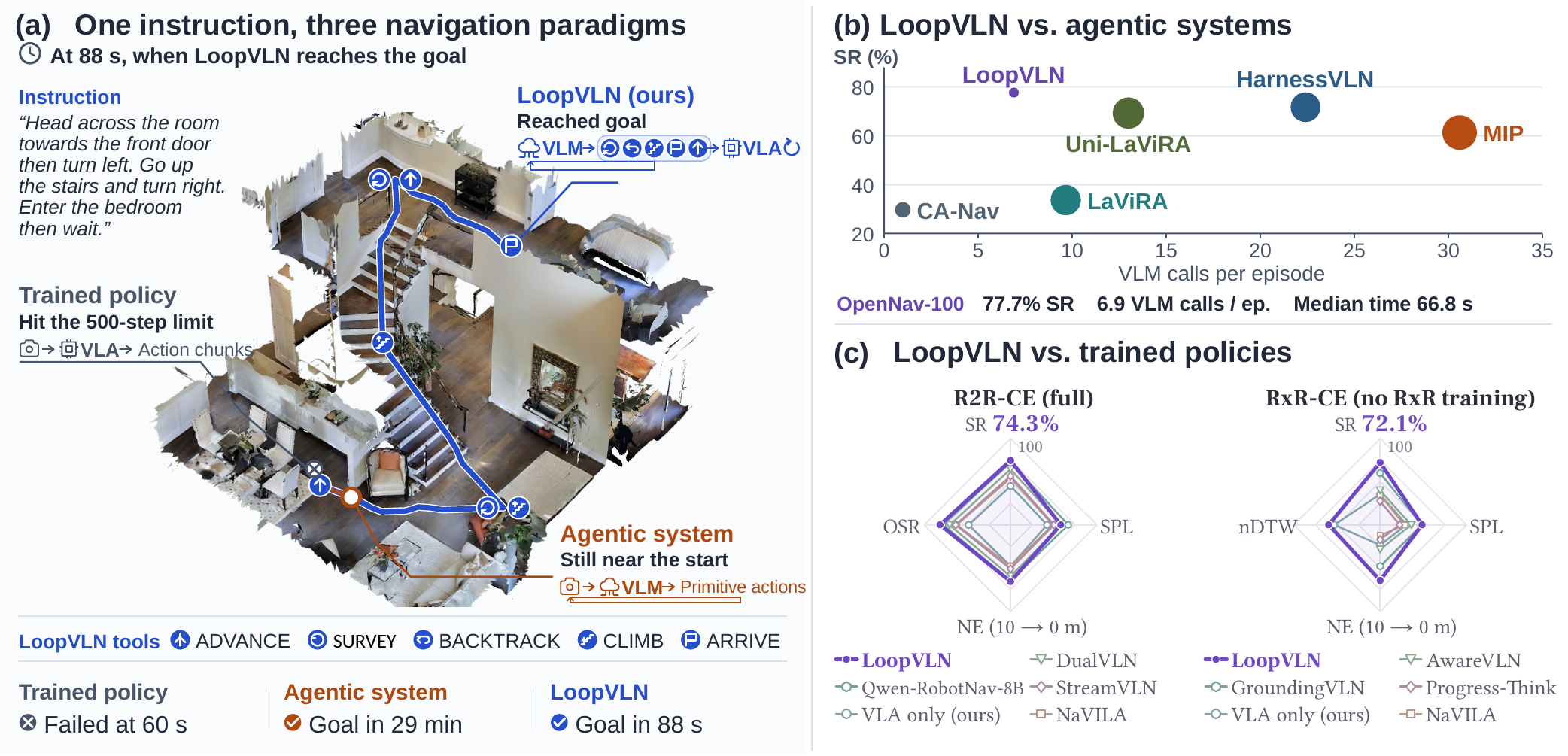}
\captionsetup{hypcap=false}
\captionof{figure}{\textbf{LoopVLN couples outer-loop VLM reasoning with inner-loop VLA execution.} \textbf{(a)} LoopVLN reaches the goal by delegating local subgoals to its VLA. \textbf{(b)} Against zero-shot agents using the same VLM, LoopVLN has the highest success rate and shortest runtime (bubble area). \textbf{(c)} LoopVLN reaches 74.3\% SR on R2R-CE and 72.1\% on RxR-CE English-1,000 without RxR training.}
\captionsetup{hypcap=true}
\label{fig:teaser}
\end{minipage}
\par
\vspace*{6pt}
}
\makeatother
\begin{document}
\maketitle
\begingroup
\renewcommand{\thefootnote}{*}
\footnotetext[1]{Corresponding author.}
\endgroup
\begin{abstract}
Recent agentic vision-and-language navigation (VLN) methods improve the flexibility of conventional VLN by invoking general-purpose foundation models to interpret observations, select actions, and revise routes. However, relying on the same high-level reasoner for primitive-action control requires frequent, expensive model invocations even for routine local movements. Even when a local subgoal such as passing through a doorway remains fixed, physical execution requires continuous visual adjustments, creating a severe bottleneck in inference latency and computational cost. To bridge this gap, we introduce \textbf{LoopVLN}, a dual-brain agentic VLN harness that couples an outer high-level reasoning loop with an inner vision-language-action (VLA) execution loop. In the inner loop, once delegated a local subgoal, a compact VLA policy autonomously predicts short action chunks from ongoing observations to adapt movements in a closed loop. For robustness to deviations, we train it on subgoal segments augmented with perturbed rollouts, expert-relabeled policy states, and explicit completion supervision. To close the outer loop, our harness monitors step-level execution and returns an execution report upon local completion, interruption, or budget exhaustion for route-level replanning and backtracking. On OpenNav-100, LoopVLN achieves a $77.7\%$ success rate (SR), outperforming our strongest baseline by $6.0$ percentage points while reducing high-level VLM calls by $69.2\%$ ($3.2\times$) and median episode time by $8.9\times$. It further achieves a state-of-the-art $74.3\%$ SR on full R2R-CE val-unseen and $72.1\%$ zero-shot SR on RxR-CE. On a Unitree G1 humanoid, it completes all 30 trials across three real-world scenes without real-world fine-tuning.
\href{https://yangning-k.github.io/LoopVLN/}{Project Page}.
\end{abstract}

\section{Introduction}

Vision-and-language navigation in continuous environments (VLN-CE) requires an agent to follow natural-language route instructions to navigate unfamiliar spaces from visual observations~\cite{Anderson_2018_CVPR,Krantz2020VLNCE}. Recent agentic VLN approaches~\cite{AgenticNav2026,Zhou2026EmbodiedAgents,Chen2026HarnessVLN} use general-purpose vision-language models (VLMs) to interpret observations, select tools, and revise routes from execution feedback. Compared with conventional end-to-end policies, these agentic systems provide stronger open-world scene understanding and flexible route correction. When the same high-level reasoner also selects low-level primitive actions, however, every minor heading adjustment or obstacle avoidance requires a full VLM inference pass. Because large reasoning models incur high latency and computational cost, querying them at every movement step severely limits real-time responsiveness. The core challenge is therefore to reduce high-level reasoning frequency while retaining visual adaptability and route revision.

A key observation in navigation is that a local subgoal remains valid over a stretch of movement even as the primitive actions needed to reach it change continuously. Passing through a doorway, for example, represents a single semantic subgoal, yet executing it requires repeated visual corrections to align with the door frame and clear nearby obstacles. To exploit this temporal hierarchy, our main idea is to decouple sparse, route-level reasoning from continuous, closed-loop subgoal execution into two coupled loops. As illustrated on the same instruction in \cref{fig:teaser}(a), existing VLN paradigms close only one side of this hierarchy: standalone learned policies~\cite{NaVILA2024,DualVLN2025,StreamVLN2025} act rapidly in a local loop but lack outer-loop deliberation to recover from wrong turns (stalling at the stairs), whereas tool-using agents~\cite{Zhou2026EmbodiedAgents,QwenRobotNav2026} deliberate in an outer loop but either follow open-loop waypoints or query the reasoner at every primitive step. Thus, prior systems struggle to jointly achieve high navigation success, low reasoning frequency, and responsive control.

To address these limitations, we introduce \textbf{LoopVLN}, a dual-brain agentic VLN harness that couples an outer reasoning loop driven by a frozen generalist reasoner (System~2, S2) with an inner execution loop driven by a compact navigation VLA (System~1, S1), as illustrated in \cref{fig:overview}. Rather than treating the local model as an open-loop action translator, we formulate S1 as a closed-loop subgoal executor. Each delegated subgoal pairs a concise sub-instruction with a reference view and an optional pixel marker to anchor the target across changing views. We train S1 on subgoal segments augmented with perturbed starts, obstacle-recovery rollouts, and expert-relabeled policy states, alongside explicit completion supervision so the policy learns both how to recover from local deviations and when to report completion. At deployment, S1 repeatedly predicts short action chunks from refreshed RGB observations within a single tool call, while the harness connects both loops by monitoring step-level execution, maintaining a decoupled route memory that separates odometry-measured movement from model-reported semantic progress, and returning an execution report to S2 for survey or replanning.

On OpenNav-100~\cite{Qiao2024OpenNav}, LoopVLN achieves a success rate (SR) of $77.7\pm0.6\%$, the highest in our shared-backbone comparison (\cref{fig:teaser}(b,c)). It records $60.3\%$ SPL, 6.9 high-level VLM calls per episode, and a median episode time of 66.8\,s, surpassing HarnessVLN under the shared backbone by $6.0$ SR and $7.8$ SPL points while reducing VLM calls by $3.2\times$ (from 22.4) and measured median episode time by $8.9\times$ (from 596.2\,s). Furthermore, LoopVLN achieves a state-of-the-art $74.3\%$ SR on full R2R-CE val-unseen and $72.1\%$ zero-shot SR on RxR-CE~\cite{Ku2020RxR} without RxR training. On a Unitree G1 humanoid robot, LoopVLN succeeds in all 30 real-world trials ($100\%$ SR) across three scenes without real-world fine-tuning.

Our contributions are threefold:
\begin{itemize}
    \item We propose a dual-brain agentic VLN harness that couples an outer VLM reasoning loop with an inner VLA subgoal execution loop, reducing the latency associated with repeated high-level calls.
    \item We train a subgoal-conditioned VLA to predict short action chunks and signal local completion. At deployment, the harness monitors each action and tracks physical movement separately from reported subgoal progress to support backtracking and replanning.
    \item On OpenNav-100, LoopVLN surpasses the strongest baseline using the same reasoner by $6.0$ SR points, with $69.2\%$ fewer high-level VLM calls and an $8.9\times$ speedup in median episode time. It achieves state-of-the-art SR on full R2R-CE val-unseen and reaches $72.1\%$ zero-shot SR on RxR-CE. LoopVLN also completes all 30 Unitree G1 trials without real-world fine-tuning.
\end{itemize}

\section{Related Work}
\label{sec:related_work}

\paragraph{Learned policies and pretrained planners in VLN.}
Supervised approaches learn navigation control by planning over evolving topological maps~\cite{An2023ETPNav}, predicting actions from streaming visual histories~\cite{Zhang2024NaVid,StreamVLN2025}, or grounding subgoals to navigable pixels to reduce high-level model queries~\cite{Bao2026Goal2Pixel}. Training-free approaches use pretrained foundation models for verbal reasoning~\cite{Zhou2023NavGPT}, map-guided planning~\cite{Chen2024MapGPT}, value-map construction~\cite{Long2024InstructNav}, or continuous navigation~\cite{Qiao2024OpenNav}. To bridge these two paradigms, LoopVLN confines task-specific learning to closed-loop local subgoal execution while retaining a frozen VLM for route deliberation and recovery.

\paragraph{Agentic navigation and tool-use harnesses.}
Agentic navigation extends reasoning and action loops~\cite{Yao2022ReAct} with specialized navigation tools. Specifically, AgenticNav~\cite{AgenticNav2026} exposes motion, perception, and memory tools, HarnessVLN~\cite{Chen2026HarnessVLN} integrates spatial memory, proposal validation, and execution feedback, and NavProbe~\cite{Liu2026NavProbe} actively retrieves evidence from memory. Meanwhile, Astra~\cite{Dai2026AstraNav} and Embodied Agents Take Control (MIP)~\cite{Zhou2026EmbodiedAgents} adopt minimal control interfaces with bounded primitive-action sequences or optional waypoint tools. Unlike these open-loop or step-queried agents, LoopVLN delegates subgoals to a learned closed-loop VLA executor inside a step-monitored harness, substantially cutting high-level queries.

\paragraph{Hierarchical and dual-system embodied control.}
Hierarchical control includes skill-grounded planning~\cite{SayCan2022}, execution feedback~\cite{Huang2022InnerMonologue}, dual-system manipulation or humanoid architectures~\cite{Bu2024RoboDual,Shi2025HiRobot,Nvidia2025GR00TN1}, and manipulation agents that invoke VLA skills within workspace-bounded views~\cite{Lei2026VLAsAsTools,Chen2026VoLo,Zhang2026HarnessVLA}. In continuous navigation, where ego-motion continually shifts views across rooms, NaVILA~\cite{NaVILA2024} sends language commands to a legged locomotion policy, while DualVLN~\cite{DualVLN2025} and SEDualVLN~\cite{SEDualVLN2026} pair slow scene or 3D map grounding with fast local trajectory or action generation. LaViRA~\cite{Ding2025LaViRA} and Uni-LaViRA~\cite{Ding2026UniLaViRA} combine reasoning, visual grounding, and action translation with memory and backtracking. Most closely related, Qwen-RobotNav~\cite{QwenRobotNav2026} pairs a trained upper planner that issues natural-language subgoals with a reactive waypoint executor returning trajectory summaries. In contrast, LoopVLN couples a frozen VLM with a pixel-anchored, chunk-refreshed VLA executor governed by explicit completion checks. This design mitigates execution drift without planner training, yielding high efficiency and zero-shot generalization.

\section{Method}
\label{sec:method}
\begin{figure*}[t]
\centering
\includegraphics[width=0.82\textwidth]{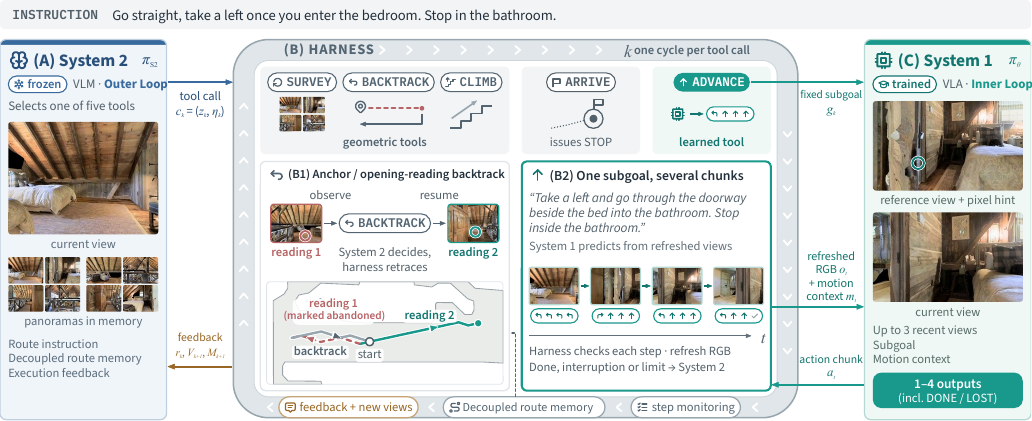}
\caption{\textbf{Overview of the LoopVLN dual-brain harness.} \textbf{(A)} In the outer loop, frozen S2 interprets the instruction and selects tools. \textbf{(B)} The harness couples both loops via geometric recovery (\textbf{B1}: opening-reading backtrack) and step monitoring (\textbf{B2}: multi-chunk execution). \textbf{(C)} In the inner loop, S1 predicts action chunks from refreshed views under a fixed subgoal until the harness returns a report to S2.}
\label{fig:overview}
\end{figure*}

In vision-and-language navigation in continuous environments (VLN-CE), an agent follows a natural-language instruction $I$ to navigate an unfamiliar scene and decides where to stop. As illustrated in \cref{fig:overview}, LoopVLN separates route-level reasoning from responsive local control through a dual-brain harness that couples two closed loops. In the outer reasoning loop (\cref{fig:overview}(A), \cref{sec:tools}), a frozen vision-language model, S2 ($\pi_{\mathrm{S2}}$), interprets the instruction, selects tools from visual observations and route context, and determines task completion. In the inner VLA execution loop (\cref{fig:overview}(C), \cref{sec:local}), a compact navigation-trained policy, S1 ($\pi_\theta$), executes delegated subgoals from refreshed RGB observations. The harness (\cref{fig:overview}(B), \cref{sec:recovery}) couples these two loops: invoking \texttt{ADVANCE} initiates closed-loop local execution where S1 repeatedly predicts short action chunks under a fixed subgoal (\cref{fig:overview}(B2)), while the harness monitors each primitive movement and returns an execution report to S2 upon local completion, interruption, or budget exhaustion (\cref{alg:task_execution}), confining navigation-specific learning to local control.

\subsection{Outer Reasoning Loop and Navigation Tools}
\label{sec:tools}

We index outer-loop decisions by $k$ and inner-loop primitive steps by $t$, as a single high-level decision can trigger multiple primitive movements. At decision step $k$ of the outer reasoning loop, S2 receives the instruction $I$, visual observations $V_k$, a route summary $M_k$, the preceding execution report $r_{k-1}$ (with $r_{-1}=\varnothing$), and the available tool set $\mathcal{A}_k$. Here $V_k$ contains the current RGB image and stored panoramas from initialization and surveys, each comprising front, right, back, and left views at $90^\circ$ intervals, while $M_k$ summarizes visited places, odometry-tracked links, and reported instruction progress from the decoupled route memory. S2 outputs a decision command $c_k$, comprising a tool $z_k$ and arguments $\eta_k$:
\begin{equation}
    c_k=(z_k,\eta_k)=\pi_{\mathrm{S2}}(I,V_k,M_k,r_{k-1},\mathcal{A}_k).
    \label{eq:system2}
\end{equation}
At each outer-loop decision, S2 reports visual evidence and instruction progress. The harness records this information and enforces state-dependent preconditions on the available tools $\mathcal{A}_k$.

\begin{table}[t]
    \centering
    \caption{\textbf{Navigation tools.} S2 selects tools, while the harness coordinates learned closed-loop execution and geometric routines.}
    \label{tab:tools}
    \small
    \begin{tabular}{@{}lp{0.70\columnwidth}@{}}
        \toprule
        Tool & Arguments and execution \\
        \midrule
        \texttt{ADVANCE} & Sub-instruction, landmark, reference view, optional pixel: learned closed-loop execution. \\
        \texttt{SURVEY} & No arguments: acquire four views in place. \\
        \texttt{BACKTRACK} & Listed target: retrace recorded movement. \\
        \texttt{CLIMB} & Stair view and pixel: align, then execute bounded forward motion. \\
        \texttt{ARRIVE} & Optional view and pixel: commit to stopping, with a bounded approach if supplied. \\
        \bottomrule
    \end{tabular}
\end{table}

\texttt{ADVANCE} specifies a sub-instruction $u_k$ describing a local subgoal and stopping condition, a landmark label, a reference view $v_k^{\mathrm{ref}}$, and an optional pixel coordinate $p_k$. The delegated subgoal command $g_k$ is formulated as:
\begin{equation}
    g_k = (u_k,\widetilde v_k^{\mathrm{ref}}), \quad \text{where} \quad \widetilde v_k^{\mathrm{ref}} = \operatorname{mark}(v_k^{\mathrm{ref}},p_k),
    \label{eq:local_command}
\end{equation}
where $\operatorname{mark}$ renders a visual pixel marker on $v_k^{\mathrm{ref}}$ when $p_k$ is specified and preserves the raw view otherwise, while the landmark indexes the topological node in $M_k$. \Cref{fig:overview}(C) illustrates a bathroom subgoal grounded at its doorway: language specifies the intended room and stopping condition, while the pixel marker disambiguates the doorway and anchors the target across changing views. Building on tool-calling navigation paradigms~\cite{AgenticNav2026,Chen2026HarnessVLN}, we structure the five tools in \cref{tab:tools} according to the distinct operational needs at each route decision point. Specifically, when the next local objective is clear, \texttt{ADVANCE} delegates closed-loop subgoal execution to S1, whereas when visual evidence is ambiguous or a chosen branch proves incorrect, \texttt{SURVEY} acquires panoramic views in place and \texttt{BACKTRACK} retraces recorded movement, while \texttt{CLIMB} provides a dedicated geometric routine for stairs. Finally, keeping \texttt{ARRIVE} distinct reserves task-level stopping authority for S2, as S1 only judges completion of its current subgoal.

\subsection{Inner VLA Execution Loop and Training}
\label{sec:local}

\paragraph{Closed-loop action-chunk execution.}
Invoking \texttt{ADVANCE} at primitive step $t_k$ enters the inner VLA execution loop, where S1 pursues the fixed subgoal command $g_k$ using refreshed context at each chunk boundary. At step $t \geq t_k$, its input $x_t$ comprises the current RGB image $o_t$, up to three recent views $h_t$, and motion context $m_t$ (the reference view's relative direction, approximate forward travel, and net heading change since the call began), from which it predicts a chunk of one to four outputs:
\begin{equation}
    x_t = (g_k,o_t,h_t,m_t), \quad \mathbf{a}_t = \pi_\theta(x_t), \quad 1\leq |\mathbf{a}_t|\leq 4.
    \label{eq:system1}
\end{equation}
Movement outputs are \texttt{FORWARD} ($0.25$\,m), \texttt{LEFT} ($30^\circ$), and \texttt{RIGHT} ($30^\circ$). The harness executes them sequentially, updating observations and checking execution after each primitive step. Uninterrupted chunk exhaustion triggers subsequent predictions up to a horizon bound $B_k$ ($48$ primitive actions, \cref{tab:supp_chunk_budget}), allowing inner-loop rollout length to adapt to subgoal geometry (\cref{fig:overview}(B2)). Emitting \texttt{DONE} or a validated \texttt{LOST} token exits the inner loop and yields control back to S2, decoupling local subgoal completion from global episode termination.

\paragraph{Policy training.}
Training equips S1 with subgoal following, deviation recovery, and local completion signaling. We align Fine-Grained R2R (FG-R2R)~\cite{Hong2020FGR2R} sub-instructions with continuous R2R-CE~\cite{Krantz2020VLNCE} paths and join one to three adjacent segments into local subgoal tasks with varied scope and explicit endpoints, holding out all RxR data to evaluate zero-shot cross-dataset transfer to RxR-CE. Additional short EnvDrop~\cite{Tan2019EnvDrop} segments receive generated instructions grounded in route views and geometry to cover concise S2 phrasing. A geometric expert produces action-chunk targets ending in \texttt{DONE} at subgoal completion. To expose the policy to imperfect trajectories, we combine perturbed starts, noisy actions, and obstacle-directed rollouts with DAgger-style state aggregation~\cite{Ross2011DAgger} that relabels policy-visited states using the expert. Similar on-policy recovery rollouts are widely adopted in recent VLN policies~\cite{An2023ETPNav,CorrectNav2025,QwenRobotNav2026}, and all our training states are collected strictly within the standard 55 MP3D training scenes. Auxiliary terminal-state examples supervise arrival judgments near subgoal endpoints.

We adapt Qwen3.5-4B's language and vision modules with LoRA~\cite{LoRA2021} while keeping S2 frozen, optimizing $\theta$ via masked response-token cross-entropy:
\begin{equation}
    \mathcal{L}(\theta)=-\mathbb{E}_{(x,y)\sim\mathcal{D}}
    \sum_{j=1}^{|y|}\log p_\theta(y_j\mid x,y_{<j}),
    \label{eq:training}
\end{equation}
where $y$ is the tokenized target response and $\mathcal{D}$ combines the supervision sources above. Data construction, mixtures, and training schedules are detailed in \cref{sec:supp_impl}.

\subsection{Dual-Loop Coupling and Route Recovery}
\label{sec:recovery}

The harness couples the inner and outer loops by formalizing the boundary conditions under which local VLA execution yields control back to S2 (\cref{fig:overview}(B2)). An \texttt{ADVANCE} rollout starting at step $t_k$ with horizon $B_k$ terminates at:
\begin{equation}
    T_k=\min\{t\geq t_k:\; E_t\lor H_t \lor(t-t_k\geq B_k)\},
    \label{eq:tool_return}
\end{equation}
where $E_t$ indicates policy-signaled termination (\texttt{DONE} or \texttt{LOST}), and $H_t$ evaluates task-agnostic kinematic and topological invariants that detect motion stagnation, repeated collisions, heading oscillation, spatial cycles, or entry into pruned branches.

At step $T_k$, the harness abstracts the continuous rollout into a structured execution report $r_k=(e_k,n_k,d_k)$ summarizing the termination mode, primitive step count, and traversed displacement. Together with refreshed observations $V_{k+1}$ and updated route summary $M_{k+1}$, $r_k$ closes the outer loop to condition S2's next decision (\cref{eq:system2}), grounding high-level reassessment in physical execution outcomes.

Furthermore, because high-level VLMs may hallucinate instruction progress from partial visual matches, we design a decoupled route memory that separates odometry-verified spatial topology from model-inferred semantic state. Specifically, the memory distinguishes three recovery targets for \texttt{BACKTRACK}: verified \emph{progress anchors}, committed only upon joint S1--S2 consensus (S1 signals \texttt{DONE} and S2 advances the instruction state), unverified \emph{destination sightings}, buffered separately to prevent premature stopping, and multi-hypothesis \emph{opening readings} (\cref{fig:overview}(B1)). By representing initial directional ambiguity as explicit hypothesis branches from the origin, S2 can prune a refuted trajectory as abandoned and systematically test alternative readings (\cref{sec:supp_impl,tab:supp_recovery}).

\section{Experiments}
\label{sec:experiments}

\subsection{Experimental Setup}
\begin{table*}[t]
    \centering
    \caption{\textbf{Comparison with agentic navigation systems.} Published scores are grouped by evaluation set. LoopVLN pairs an R2R-trained local policy with a frozen reasoner, while published results provide system-level context under their reported protocols (O: OpenNav-100, U: Uni-LaViRA's 100 episodes, F: full split, US: en-US, details in \cref{sec:supp_protocol}). Bold marks LoopVLN. Dashes denote unreported values.}
    \label{tab:agent_results}
    \footnotesize
    \setlength{\tabcolsep}{2.65pt}
    \begin{tabular*}{\textwidth}{@{\extracolsep{\fill}}lcrrrrcrrrr@{}}
        \toprule
        & \multicolumn{5}{c}{R2R-CE val-unseen} & \multicolumn{5}{c}{RxR-CE val-unseen} \\
        \cmidrule(lr){2-6}\cmidrule(l){7-11}
        Method & Set & NE$\downarrow$ & OSR$\uparrow$ & SR$\uparrow$ & SPL$\uparrow$ & Set & NE$\downarrow$ & SR$\uparrow$ & SPL$\uparrow$ & nDTW$\uparrow$ \\
        \midrule
        \multicolumn{11}{@{}l}{\emph{Published results on Open-Nav's 100 R2R-CE episodes}} \\
        Open-Nav~\cite{Qiao2024OpenNav} & O & 6.7 & 23.0 & 19.0 & 16.1 & -- & -- & -- & -- & -- \\
        LaViRA~\cite{Ding2025LaViRA} & O & 6.5 & 48.7 & $38.3\!\pm\!0.6$ & 28.3 & -- & -- & -- & -- & -- \\
        AgenticNav~\cite{AgenticNav2026} & O & 5.2 & 65.0 & 55.0 & 48.4 & -- & -- & -- & -- & -- \\
        Astra agent~\cite{Dai2026AstraNav} & O & 3.0 & 80.7 & $75.7\!\pm\!1.5$ & 65.6 & -- & -- & -- & -- & -- \\
        \midrule
        \multicolumn{11}{@{}l}{\emph{Published results on their reported episode sets}} \\
        HarnessVLN~\cite{Chen2026HarnessVLN} & F & 4.1 & 70.7 & 59.6 & 43.6 & US & 6.5 & 51.4 & 38.1 & 55.6 \\
        Uni-LaViRA~\cite{Ding2026UniLaViRA} & U & 3.7 & 73.7 & $60.7\!\pm\!2.1$ & 47.7 & U & 6.5 & $51.3\!\pm\!2.3$ & 34.0 & 53.7 \\
        HAM-VLN~\cite{HAMVLN2026} & U & 3.9 & 78.7 & $61.0\!\pm\!1.7$ & 48.1 & U & 6.3 & $52.7\!\pm\!1.5$ & 35.7 & 54.3 \\
        NavProbe~\cite{Liu2026NavProbe} & U & 3.5 & 78.0 & 71.7 & 55.8 & U & 5.4 & 55.3 & 38.6 & 53.9 \\
        \midrule
        \multicolumn{11}{@{}l}{\emph{Our evaluations with GPT-6.1 Sol (three-run means, with SR shown as mean $\pm$ sample standard deviation)}} \\
        CA-Nav~\cite{CANav2024} & O & 7.6 & 51.7 & $29.7\!\pm\!0.6$ & 11.5 & -- & -- & -- & -- & -- \\
        LaViRA~\cite{Ding2025LaViRA} & O & 5.8 & 37.3 & $33.7\!\pm\!1.5$ & 29.9 & -- & -- & -- & -- & -- \\
        Uni-LaViRA~\cite{Ding2026UniLaViRA} & O & 3.9 & 79.3 & $69.3\!\pm\!2.1$ & 51.6 & -- & -- & -- & -- & -- \\
        HarnessVLN~\cite{Chen2026HarnessVLN} & O & 3.8 & 80.3 & $71.7\!\pm\!1.2$ & 52.5 & -- & -- & -- & -- & -- \\
        MIP (primitive actions)~\cite{Zhou2026EmbodiedAgents} & O & 5.4 & 69.3 & $61.3\!\pm\!3.2$ & 52.8 & -- & -- & -- & -- & -- \\
        \textbf{LoopVLN (Ours)} & O & \textbf{3.4} & \textbf{84.7} & $\boldsymbol{77.7\!\pm\!0.6}$ & \textbf{60.3} & U & \textbf{3.7} & $\boldsymbol{72.3\!\pm\!5.1}$ & \textbf{50.6} & \textbf{64.4} \\
        \textbf{LoopVLN (Ours)} & U & \textbf{3.0} & \textbf{85.0} & $\boldsymbol{73.7\!\pm\!1.5}$ & \textbf{56.6} & -- & -- & -- & -- & -- \\
        \bottomrule
    \end{tabular*}
\end{table*}

We conduct evaluations on R2R-CE~\cite{Krantz2020VLNCE} val-unseen (1,839 episodes), OpenNav-100~\cite{Qiao2024OpenNav} (a public 100-episode R2R-CE benchmark), and RxR-CE~\cite{Ku2020RxR} val-unseen. For RxR-CE, we evaluate on a stratified 1,000-episode English subset (\emph{English-1,000}) spanning all validation scenes, locales, and route-length terciles, and on Uni-LaViRA's 100-episode English subset (\emph{English-100})~\cite{Ding2026UniLaViRA}. We report standard evaluation metrics: success rate (SR, \%), success weighted by path length (SPL, \%), navigation error (NE, m), oracle success rate (OSR, \%), and normalized dynamic time warping (nDTW, \%), where an episode succeeds upon stopping within 3\,m geodesic distance of the goal.

S2 is frozen GPT-6.1 Sol. We re-evaluate primitive-action MIP~\cite{Zhou2026EmbodiedAgents} alongside representative agentic baselines (CA-Nav~\cite{CANav2024}, LaViRA~\cite{Ding2025LaViRA}, Uni-LaViRA~\cite{Ding2026UniLaViRA}, and HarnessVLN~\cite{Chen2026HarnessVLN}) under the shared frozen GPT-6.1 Sol backbone (\cref{tab:agent_results,tab:efficiency}), while also listing each method's originally reported scores for reference. All compared agentic baselines use medium reasoning effort for high-level calls in the main comparison. Furthermore, we evaluate LoopVLN across four distinct reasoning backbones without retraining S1 (\cref{tab:supp_models}). S1 is Qwen3.5-4B adapted with LoRA on local subgoal tasks from 55 MP3D training scenes without any RxR data. All evaluations enforce a 500-primitive-action episode limit, and standalone S1 (\emph{S1 only}) receives the full route instruction. Protocols and full benchmark tables are in \cref{sec:supp_protocol,sec:supp_full_comparisons}.

\subsection{Agentic Navigation and Inference Efficiency}
\label{sec:agent_results}
\label{sec:efficiency}
We first compare LoopVLN with agentic baselines across reported benchmarks and under a shared GPT-6.1 Sol reasoner (\cref{tab:agent_results,tab:efficiency}). On OpenNav-100, LoopVLN leads the shared-backbone comparison in both SR ($77.7\%$) and SPL ($60.3\%$). Compared with HarnessVLN ($71.7\%$ SR), LoopVLN uses 6.9 versus 22.4 high-level VLM calls per episode. Under the reported settings, median episode times are 66.8\,s and 596.2\,s, respectively ($8.9\times$). On Uni-LaViRA's 100-episode sets, it reaches $73.7\%$ SR on R2R-CE and $72.3\%$ on RxR-CE English-100 (\cref{tab:supp_runs}). These gains stem from decoupling global deliberation from local control: one-shot planning (CA-Nav, $29.7\%$ SR) cannot recover from drift, and step- or waypoint-queried agents (MIP, 30.6 calls, and HarnessVLN, 22.4 calls) incur heavy latency, whereas LoopVLN delegates local visual corrections to S1 and queries S2 only when subgoals complete or stall.

\begin{table}[t]
    \centering
    \caption{\textbf{Performance and efficiency on OpenNav-100} under GPT-6.1 Sol (three-run means, with sample SD for SR). VLM calls count main S2 decisions per episode, and Time (s) is the mean of the three run medians (\cref{sec:supp_fixed_efficiency}).}
    \label{tab:efficiency}
    \footnotesize
    \setlength{\tabcolsep}{3pt}
    \begin{tabular}{@{}lrrrr@{}}
        \toprule
        Method & SR$\uparrow$ & SPL$\uparrow$ & VLM calls$\downarrow$ & Time$\downarrow$ \\
        \midrule
        CA-Nav~\cite{CANav2024} & $29.7\!\pm\!0.6$ & 11.5 & \textbf{1.0} & 161.7 \\
        LaViRA~\cite{Ding2025LaViRA} & $33.7\!\pm\!1.5$ & 29.9 & 9.7 & 618.5 \\
        Uni-LaViRA~\cite{Ding2026UniLaViRA} & $69.3\!\pm\!2.1$ & 51.6 & 13.0 & 660.2 \\
        HarnessVLN~\cite{Chen2026HarnessVLN} & $71.7\!\pm\!1.2$ & 52.5 & 22.4 & 596.2 \\
        MIP~\cite{Zhou2026EmbodiedAgents} & $61.3\!\pm\!3.2$ & 52.8 & 30.6 & 798.7 \\
        LoopVLN & $\boldsymbol{77.7\!\pm\!0.6}$ & \textbf{60.3} & 6.9 & \textbf{66.8} \\
        \bottomrule
    \end{tabular}
\end{table}

\begin{table*}[t]
    \centering
    \caption{\textbf{Comparison with learning-based methods} on full R2R-CE val-unseen (1,839 episodes) and RxR-CE val-unseen (English-1,000 for LoopVLN and S1 only). FT data: scenes / trajectories, $s$: step/clip samples, $+$: extra data, $\ast$: 9.6k base R2R trajectories with subgoal and DAgger augmentation (2.26M entries, details in \cref{sec:supp_protocol}). Bold highlights our results.}
    \label{tab:trained_results}
    \footnotesize
    \setlength{\tabcolsep}{2.3pt}
    \begin{tabular}{@{}llccrrrrrrrr@{}}
        \toprule
        & & & & \multicolumn{4}{c}{R2R-CE val-unseen} & \multicolumn{4}{c}{RxR-CE val-unseen} \\
        \cmidrule(lr){5-8}\cmidrule(l){9-12}
        Method & Model & \shortstack{FT data\\scenes / traj.} & RxR train & NE$\downarrow$ & OSR$\uparrow$ & SR$\uparrow$ & SPL$\uparrow$ & NE$\downarrow$ & SR$\uparrow$ & SPL$\uparrow$ & nDTW$\uparrow$ \\
        \midrule
        \multicolumn{12}{@{}l}{\emph{Panoramic waypoint models}} \\
        HNR~\cite{Wang2024HNR} & -- & -- / -- & \checkmark & 4.4 & 67.0 & 61.0 & 51.0 & 5.5 & 56.4 & 46.7 & 63.6 \\
        \midrule
        \multicolumn{12}{@{}l}{\emph{Single-view video-language models}} \\
        Efficient-VLN~\cite{EfficientVLN2025} & 3B & -- / 196k & \checkmark & 4.2 & 73.7 & 64.2 & 55.9 & 3.9 & 67.0 & 54.3 & 68.4 \\
        DualVLN~\cite{DualVLN2025} & 7B & -- / -- & \checkmark & 4.1 & 70.7 & 64.3 & 58.5 & 4.6 & 61.4 & 51.8 & 70.0 \\
        CorrectNav~\cite{CorrectNav2025} & 7B & -- / 2.1M$^{s+}$ & \checkmark & 4.2 & 67.5 & 65.1 & 62.3 & 4.1 & 69.3 & 63.3 & 75.2 \\
        Qwen-RobotNav-8B~\cite{QwenRobotNav2026} & 8B & -- / 15.6M$^{s}$ & \checkmark & 4.4 & 72.7 & 65.7 & 59.6 & 4.2 & 73.4 & 63.5 & 69.9 \\
        LightNav-0~\cite{Wang2026LightNav} & 4B & 2k+ / -- & \checkmark & 3.9 & 73.7 & 68.5 & 62.8 & 3.7 & 73.6 & 64.5 & 67.4 \\
        GroundingVLN~\cite{GroundingVLN2026} & 4B & -- / 21k & \checkmark & 3.7 & 74.8 & 69.9 & 64.1 & 3.5 & 75.1 & 62.0 & 75.3 \\
        \midrule
        \multicolumn{12}{@{}l}{\emph{Video-language models with panoramic or multi-view RGB}} \\
        ABot-N0~\cite{ABotN02026} & 4B & 7,802 / 16.9M$^{s}$ & \checkmark & 3.8 & 70.8 & 66.4 & 63.9 & 3.8 & 69.3 & 60.0 & -- \\
        OmniNav~\cite{OmniNav2025} & 3B & -- / -- & \checkmark & 3.7 & 74.6 & 69.5 & 66.1 & 3.8 & 73.6 & 62.0 & -- \\
        Qwen-RobotNav-8B~\cite{QwenRobotNav2026} & 8B & -- / 15.6M$^{s}$ & \checkmark & 3.5 & 78.5 & 72.1 & 66.6 & 3.6 & 76.5 & 65.7 & 72.5 \\
        \midrule
        \multicolumn{12}{@{}l}{\emph{Trained without RxR-CE data}} \\
        NaVid~\cite{Zhang2024NaVid} & 7B & 61 / 10.8k$^{+}$ & $\times$ & 5.5 & 49.1 & 37.4 & 35.9 & 8.4 & 23.8 & 21.2 & -- \\
        Progress-Think~\cite{ProgressThink2026} & 2B+2B & -- / -- & $\times$ & -- & -- & -- & -- & 8.3 & 27.5 & 22.7 & -- \\
        NaVILA~\cite{NaVILA2024} & 8B & -- / -- & $\times$ & -- & -- & -- & -- & 8.8 & 34.3 & 28.2 & -- \\
        AwareVLN~\cite{AwareVLN2026} & 8B & -- / -- & $\times$ & -- & -- & -- & -- & 7.2 & 39.8 & 36.0 & -- \\
        GroundingVLN~\cite{GroundingVLN2026} & 4B & -- / -- & $\times$ & -- & -- & -- & -- & 5.2 & 59.9 & 48.2 & -- \\
        \midrule
        LoopVLN (S1 only) & 4B & 55 / 9.6k$^{+\ast}$ & $\times$ & 5.2 & 48.6 & 44.8 & 42.1 & 7.7 & 35.2 & 30.8 & 53.2 \\
        \textbf{LoopVLN (Ours)} & GPT-6.1 Sol+4B & 55 / 9.6k$^{+\ast}$ & $\times$ & \textbf{3.4} & \textbf{81.7} & \textbf{74.3} & \textbf{58.0} & \textbf{3.6} & \textbf{72.1} & \textbf{48.5} & \textbf{59.5} \\
        \bottomrule
    \end{tabular}
\end{table*}

\begin{table*}[t]
\begin{minipage}[t]{0.48\textwidth}
    \centering
    \caption{\textbf{Architecture comparisons on OpenNav-100.} All variants use GPT-6.1 Sol, and learned executors share S1 weights (LoopVLN best-SR run).}
    \label{tab:ablations}
    \small
    \setlength{\tabcolsep}{4pt}
    \begin{tabular}{@{}lrrr@{}}
        \toprule
        Variant & SR$\uparrow$ & SPL$\uparrow$ & VLM calls \\
        \midrule
        Geometric executor & 65.0 & 47.8 & 9.8 \\
        Fixed initial plan + S1 & 44.0 & 38.7 & 1.0 \\
        LoopVLN & \textbf{78.0} & \textbf{61.3} & 6.6 \\
        \bottomrule
    \end{tabular}
\end{minipage}\hfill
\begin{minipage}[t]{0.48\textwidth}
    \centering
    \caption{\textbf{Executor and feedback ablations on OpenNav-100.} All variants use GPT-6.1 Sol in S2 (LoopVLN best-SR run).}
    \label{tab:executor_feedback}
    \footnotesize
    \setlength{\tabcolsep}{4pt}
    \begin{tabular}{@{}lrrr@{}}
        \toprule
        Variant & SR$\uparrow$ & SPL$\uparrow$ & VLM calls \\
        \midrule
        Full system (control) & \textbf{78.0} & \textbf{61.3} & 6.6 \\
        \midrule
        \multicolumn{4}{@{}l}{\emph{Local executor}} \\
        GPT-6.1 Sol as executor & 70.0 & 53.6 & 8.8 \\
        \midrule
        \multicolumn{4}{@{}l}{\emph{Execution monitoring and reports}} \\
        Without execution checks & 70.0 & 55.1 & 6.1 \\
        Without execution report & 75.0 & 59.0 & 7.1 \\
        \bottomrule
    \end{tabular}
\end{minipage}
\end{table*}

To examine how inner-loop autonomy drives this efficiency, we vary the per-call \texttt{ADVANCE} budget from 4 to 48 primitive actions (\cref{tab:supp_measured_efficiency,tab:supp_chunk_budget}). Raising the budget from 4 to 48 actions lifts SR from $63.0\%$ to $78.0\%$ while reducing mean VLM calls per episode from 19.6 to 6.6 and token cost from \$0.220 to \$0.070 per episode. Across an episode, S1 executes 21.1 action-chunk predictions locally, showing that a sufficient budget lets S1 finish multi-chunk subgoals autonomously before returning control to S2.

\subsection{Learning-Based Comparison and Transfer}
\label{sec:trained_results}
\begin{figure*}[t]
\centering
\includegraphics[width=0.80\textwidth]{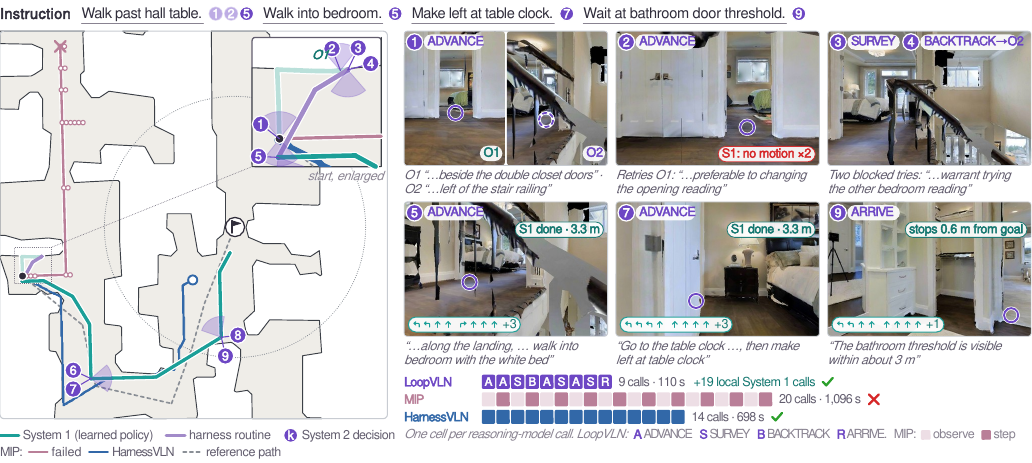}
\caption{\textbf{Recovering from a blocked doorway on OpenNav-100.}
Map numbers link S2 decisions to camera views. After two stalled attempts near the closet, S2 surveys and backtracks to the opening beside the stair railing, reaching the bathroom threshold in nine VLM calls (19 S1 chunk predictions) versus 20--26 calls for primitive-action MIP and 14 for HarnessVLN.}
\label{fig:qualitative}
\end{figure*}

We next compare LoopVLN with supervised policies on full R2R-CE val-unseen (\cref{tab:trained_results}). S1 uses a single forward-facing camera. At initialization and during \texttt{SURVEY}, the agent turns in place to acquire four views for S2 with the same camera. LoopVLN achieves a state-of-the-art SR of $74.3\%$ ($81.7\%$ OSR, 3.4\,m NE), surpassing single-view GroundingVLN~\cite{GroundingVLN2026} ($69.9\%$ SR) and panoramic Qwen-RobotNav-8B~\cite{QwenRobotNav2026} ($72.1\%$ SR, 15.6M samples). Although LoopVLN attains higher SR than Qwen-RobotNav-8B, its SPL is lower ($58.0\%$ vs.\ $66.6\%$): when S2 invokes \texttt{SURVEY} and \texttt{BACKTRACK} to salvage an ambiguous turn, the distance already traveled along the abandoned branch still penalizes SPL (\cref{fig:qualitative}).

Without RxR training, LoopVLN achieves $72.1\%$ SR and $48.5\%$ SPL on RxR-CE English-1,000 (\cref{tab:trained_results,tab:supp_representative}). S2 translates long RxR instructions into concise, pixel-anchored subgoals for S1. Comparing episode outcomes against standalone S1 further explains the SR--SPL gap (\cref{sec:supp_rxr_efficiency}): LoopVLN solves 410 episodes that S1 misses while missing only 41 that S1 solves, yet averages 12.32\,m versus 7.77\,m on their 311 shared successes because active verification and backtracking trade path directness for completion.

\begin{figure}[!t]
    \centering
    \includegraphics[width=.58\linewidth]{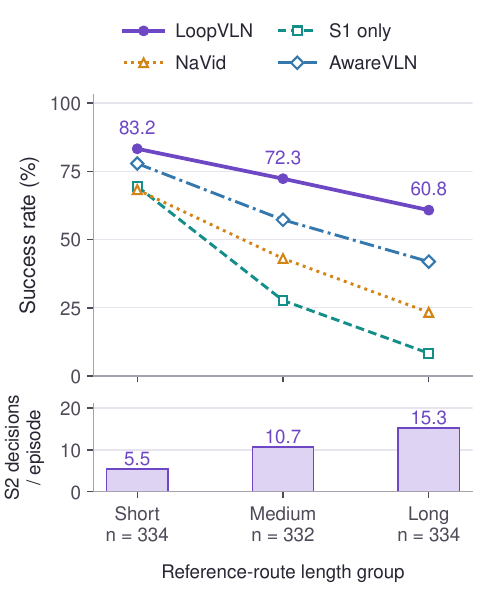}
    \caption{\textbf{Navigation across route lengths on RxR-CE.} Top: success rate by route length on English-1,000. We evaluated NaVid and AwareVLN on the same English-1,000 episodes using their released checkpoints. Bottom: mean high-level S2 decisions (VLM calls) per episode for LoopVLN.}
    \label{fig:rxr_route_length}
\end{figure}

Stratifying English-1,000 into short, medium, and long route terciles (\cref{fig:rxr_route_length}), standalone S1 degrades from $69.5\%$ to $27.7\%$ and $8.4\%$ SR, whereas LoopVLN sustains $83.2\%$, $72.3\%$, and $60.8\%$ SR (+13.8, +44.6, and +52.4 points). While open-loop drift compounds rapidly over long horizons for S1 alone, LoopVLN scales high-level VLM calls from 5.5 to 10.7 and 15.3 per episode to arrest drift.

\subsection{Ablation Study}
\label{sec:ablations}

\noindent\textbf{Coupled outer and inner loops.} Each variant in \cref{tab:ablations,tab:executor_feedback} is evaluated once on OpenNav-100. Both tables use the third full-system run as the control (tied for highest SR, with the higher SPL). Replacing S1 with a Fast Marching Method (FMM) planner that tracks S2 pixel targets on depth maps drops SR from $78.0\%$ to $65.0\%$ ($47.8\%$ SPL) despite VLM calls rising from 6.6 to 9.8, while retaining S1 under a fixed initial plan (1.0 call) yields $44.0\%$ SR ($38.7\%$ SPL). Frequent replanning thus cannot offset a local executor lacking visual-language adaptability at doorways and stopping cues, whereas S1 alone corrects motion within a subgoal but cannot revise a mistaken route.

\noindent\textbf{Learned VLA executor and S2 modularity.} Replacing LoRA-adapted S1 with zero-shot GPT-6.1 Sol under the identical action-chunk interface (\cref{tab:executor_feedback}) lowers SR from $78.0\%$ to $70.0\%$ ($53.6\%$ SPL), raises VLM calls from 6.6 to 8.8, and doubles token cost from \$0.070 to \$0.148 per episode. Local VLA adaptation is thus both more accurate and more economical than prompting a frontier VLM for low-level control. The same S1 supports four S2 backbones (\cref{tab:supp_models}). Replacing S2 with a reference-path oracle yields $96.0\%$ SR with the same S1 and harness (\cref{tab:supp_oracle}).

\noindent\textbf{Execution monitoring, reports, and tools.} We next ablate execution checks, reports (\cref{tab:executor_feedback}), and tools (\cref{tab:supp_tool_ablations,sec:supp_new_ablations}). Removing execution checks drops SR by $8.0$ points ($70.0\%$ SR, $55.1\%$ SPL), whereas withholding only the report yields three fewer successes in this comparison ($75.0\%$ SR, $59.0\%$ SPL, 7.1 calls). Disabling \texttt{SURVEY} or \texttt{BACKTRACK} lowers SR to $63.0\%$ or $70.0\%$, and removing \texttt{CLIMB} on multi-floor routes lowers SR from $72.4\%$ to $70.9\%$. Across three runs (\cref{tab:supp_recovery}), the basic harness achieves $70.0\!\pm\!2.0\%$ SR. Adding route memory alone yields $68.0\!\pm\!1.0\%$, while pairing memory with alternative interpretations of the opening instruction yields $77.7\!\pm\!0.6\%$.

\subsection{Qualitative Analysis}
\label{sec:analysis}
\label{sec:failure_analysis}
\noindent\textbf{Blocked-doorway recovery.} \Cref{fig:qualitative} shows a representative OpenNav-100 episode where LoopVLN recovers from an obstructed route in nine VLM calls (110\,s), versus 20--26 calls for primitive-action MIP (734--1,096\,s). After two \texttt{ADVANCE} attempts stall near the closet, the harness interrupts execution and returns a report, prompting S2 to invoke \texttt{SURVEY} and \texttt{BACKTRACK} to the opening beside the stair railing. S1 finishes 0.6\,m from the goal.

\noindent\textbf{Failure mode breakdown.} Categorizing all 83 failed attempts across three runs on RxR-CE English-100 (\cref{sec:supp_failures,fig:failures}), the main failure modes are mid-route deviations (25/83, $30\%$), multi-floor transitions (22/83, $27\%$), and stopping outside the goal radius after entering it (19/83, $23\%$). None of the 83 failures met the criterion for initial route deviation (T1).

\begin{figure}[!b]
\centering
\includegraphics[width=0.90\columnwidth]{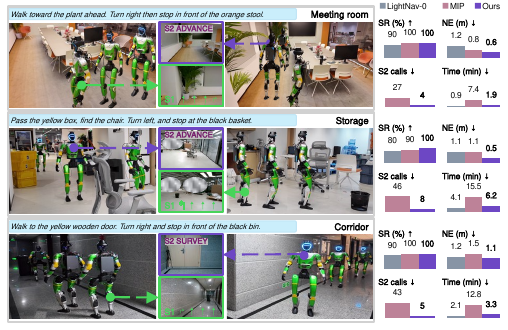}
\caption{\textbf{Real-world navigation on a Unitree G1.} Each method follows one instruction per scene in ten trials. We report SR, terminal NE (m), S2 calls, and active time.}
\label{fig:physical_robot}
\end{figure}

\subsection{Physical Robot Evaluation}
\label{sec:physical}

We deploy LoopVLN on a Unitree G1 equipped with a RealSense D455, using the R2R-trained S1 policy without real-world fine-tuning. The onboard RTX 4060 handles ROS~2 perception, safety checks, and locomotion, while a local server over Wi-Fi hosts S1 and the harness to query S2 (\cref{sec:supp_physical}). We compare LoopVLN, MIP~\cite{Zhou2026EmbodiedAgents}, and LightNav-0~\cite{Wang2026LightNav} in a meeting room, a storage area, and a corridor (\cref{fig:physical_robot}). In each scene, we repeat one scene-specific instruction ten times per method.

LoopVLN succeeds in all 30 trials ($100\%$ SR), outperforming MIP ($96.7\%$ SR) and LightNav-0 ($86.7\%$ SR) while achieving the lowest terminal navigation error (NE) in every scene. Compared with MIP, LoopVLN reduces mean high-level VLM calls by $85.3\%$ (from 38.7 to 5.7 calls) and cuts mean active episode time by approximately $68.1\%$ (from 11.9 to 3.8 minutes). These results suggest that closed-loop local execution reduces the need for high-level queries on these routes.

\section{Conclusion}
We presented LoopVLN, a dual-brain agentic navigation harness that couples an outer VLM reasoning loop with an inner VLA subgoal execution loop. By training S1 on local subgoal trajectories with deviation recovery and explicit completion supervision, and connecting it to S2 through step-level execution monitoring and a decoupled route memory, LoopVLN retains continuous visual responsiveness without frequent high-level queries. LoopVLN leads the shared-backbone comparison on OpenNav-100, achieves state-of-the-art SR on full R2R-CE, and reaches $72.1\%$ SR on RxR-CE English-1,000 without RxR training. On OpenNav-100, LoopVLN uses $69.2\%$ fewer high-level calls than HarnessVLN, with an $8.9\times$ speedup in median episode time under the reported settings. LoopVLN completes all 30 Unitree G1 trials without real-world fine-tuning. Future work will address multi-floor environments and dynamic obstacles on physical robots.

\section*{LLM Usage Statement}
Large language and vision-language models were used both as evaluated research components and as manuscript preparation tools. Specifically, GPT-6.1 Sol served as the primary frozen high-level reasoner and generated synthetic sub-instructions for EnvDrop segments, Qwen3.5-4B was fine-tuned with LoRA as the local S1 policy, and Gemini 4 Argon, GPT-5.5, and Qwen3.5-397B-A17B were evaluated as alternative high-level reasoning backbones. We used OpenAI Codex (GPT-6) and Claude (Opus 5.5) to help prepare selected figures, and Gemini 4 to improve clarity and correct grammatical errors in the manuscript.

{\small
\bibliographystyle{ieeenat_fullname}
\bibliography{references}
}
\clearpage
\maketitlesupplementary
\appendix
\raggedbottom
\renewcommand{\thefigure}{A\arabic{figure}}
\renewcommand{\theHfigure}{A\arabic{figure}}
\renewcommand{\thetable}{A\arabic{table}}
\renewcommand{\theHtable}{A\arabic{table}}
\renewcommand{\thealgorithm}{A\arabic{algorithm}}
\setcounter{figure}{0}
\setcounter{table}{0}
\setcounter{algorithm}{0}

\section{Implementation and Training}
\label{sec:supp_impl}
This section details the implementation of the coupled reasoning and VLA execution loops in our dual-brain harness. In the outer reasoning loop, frozen S2 selects tools and reassesses their outcomes, while in the inner \texttt{ADVANCE} execution loop, navigation-trained S1 predicts action chunks from refreshed observations. Local subgoal completion, execution interruption, or budget exhaustion ends the call and returns control to S2 if the episode remains active. Benchmark-specific evaluation protocols are provided in \cref{sec:supp_protocol}.

\subsection{Reasoning Interface and Tool Execution}
\paragraph{S2.}
The high-level reasoner allocates additional inference capacity to initial planning and recovery. Gemini 4 Argon uses the same interface, with normalized pixel coordinates on a 0--1000 scale converted to image coordinates.

\paragraph{Decision context and response.}
The reasoning interface combines task state with execution evidence. A fixed system prompt defines the available tools, instruction progress tracking, execution outcomes, opening interpretations, and stopping conditions. At each decision step, S2 receives the route instruction, remaining action budget, current view, route summary $M_k$, preceding execution report, and available tools, alongside newly acquired and stored panoramas. Its structured response specifies visual evidence, completed and current instruction steps, a progress stage, a brief rationale, and one tool call. At initialization, the response also records the terminal stopping condition and up to three candidate readings of the opening instruction. Model-reported semantic progress is stored separately from the harness's odometry-based movement record.

\begin{table}[t]
    \centering
    \caption{\textbf{Tool arguments and execution limits.} A pixel hint is rendered as a red circle on the referenced view. Backtracking budgets cover path retracing before reorientation.}
    \label{tab:supp_tools}
    \footnotesize
    \setlength{\tabcolsep}{3pt}
    \begin{tabular}{@{}lp{0.33\columnwidth}p{0.42\columnwidth}@{}}
        \toprule
        Tool & Arguments & Execution \\
        \midrule
        \texttt{ADVANCE} & sub-instruction, landmark, view, optional pixel & S1, at most 48 actions \\
        \texttt{SURVEY} & none & harness, four views at $90^\circ$ steps \\
        \texttt{BACKTRACK} & listed target: progress anchor, sighting, start, or start with another opening reading & harness: retrace recorded path, 60-action budget (160 for an opening reading) \\
        \texttt{CLIMB} & view and pixel of the first stair & harness: turn toward it, then at most 16 forward steps \\
        \texttt{ARRIVE} & optional view and pixel & with a pixel, S1 first approaches it for at most 12 actions, then ends the episode \\
        \bottomrule
    \end{tabular}
\end{table}

\begin{table}[t]
    \centering
    \caption{\textbf{Harness execution safeguards.} Key control rules.}
    \label{tab:supp_harness}
    \footnotesize
    \setlength{\tabcolsep}{3pt}
    \begin{tabular}{@{}p{0.23\columnwidth}p{0.73\columnwidth}@{}}
        \toprule
        Scope & Control rule \\
        \midrule
        Local call & Return to S2 on \texttt{DONE}, an unverified \texttt{LOST}, budget exhaustion, or a harness interruption. \\
        Execution checks & Detect motion stagnation, repeated collisions, heading oscillation, route cycles, and entry into abandoned branches. \\
        Episode & End on \texttt{ARRIVE} or global limits; apply fallback turns or backtracking before ending a persistent no-action stall. \\
        \bottomrule
    \end{tabular}
\end{table}

\paragraph{Local and episode termination.}
Local subgoal completion returns control to S2 while keeping the episode active, whereas task-level stopping is committed exclusively by S2 through \texttt{ARRIVE}. The harness monitors every primitive step so that \texttt{DONE}, \texttt{LOST}, or a call-level interruption terminates the current \texttt{ADVANCE} call without ending the episode. If an \texttt{ADVANCE} sub-instruction is omitted, its landmark label supplies the fallback ``go to the [landmark] and stop there.'' Supplying a valid view and pixel to \texttt{ARRIVE} triggers a bounded S1 approach guided by the final instruction clause, with motion and global checks active and route interrupts disabled.

Episode-wide limits cap execution at 500 primitive actions and 200 S2 decisions, reserving one action for an in-place stop. \Cref{tab:supp_tools,tab:supp_harness,alg:task_execution} summarize the tool interface, execution safeguards, and coupled dual-loop control flow.

\begin{algorithm}[tb]
    \caption{\textbf{Coupled reasoning and VLA execution loops.}}
    \label{alg:task_execution}
    \small
    \begin{algorithmic}[1]
        \Require Instruction $I$, models $\pi_{\mathrm{S2}}$, $\pi_\theta$, global limits
        \Ensure Trajectory $\tau$ and termination reason
        \State Initialize environment, route state, $\tau$, and $t\gets0$
        \State Acquire initial panorama $V_0$
        \State Summarize $M_0$, $k\gets0$, $r_{-1}\gets\varnothing$
        \While{episode active and within global limits} \Comment{Outer loop}
            \State Clear $E_t,H_t$ and determine available tools $\mathcal{A}_k$
            \State Select $(z_k,\eta_k)$ using S2 (\mref{eq:system2})
            \State Record reported instruction progress
            \If{$z_k=\texttt{ADVANCE}$}
                \State Set $g_k$ (\mref{eq:local_command}) and budget $B_k$
                \State Set $t_k\gets t$ and $Q\gets\varnothing$
                \While{active and no return trigger} \Comment{Inner loop}
                    \If{$Q$ is empty}
                        \State Refresh $x_t$ and predict $Q\gets\pi_\theta(x_t)$ (\mref{eq:system1})
                    \EndIf
                    \State $a\gets\operatorname{PopFront}(Q)$
                    \If{$a\in\{\texttt{DONE},\texttt{LOST}\}$}
                        \State $E_t\gets\mathrm{true}$, record local reason, and \textbf{break}
                    \EndIf
                    \State \Call{ExecutePrimitive}{$a$}
                    \State Update $H_t$ from execution checks
                \EndWhile
            \ElsIf{$z_k=\texttt{ARRIVE}$}
                \State Run an optional bounded S1 approach
                \State Record the stopping request and \textbf{break}
            \Else
                \State Execute the selected geometric tool routine
            \EndIf
            \State Apply the no-action stall safeguard if needed
            \State Form $r_k,V_{k+1}$ and route summary $M_{k+1}$
            \State $k\gets k+1$
        \EndWhile
        \State Record the episode's terminating trigger
        \State If still active, \Call{ExecutePrimitive}{\texttt{STOP}}
        \State \Return $\tau$, recorded termination reason
    \end{algorithmic}
    \smallskip
    The inner loop follows \mref{eq:tool_return}. All tool routines, including panorama acquisition and the arrival approach, invoke \textsc{ExecutePrimitive} to update $t$, $\tau$, observations, and route state, which is summarized in $M_k$. \texttt{DONE} and \texttt{LOST} consume no environment step. With a valid view and pixel, the arrival approach retains motion and global checks with route interrupts disabled. Global limits reserve a stop action so the final \texttt{STOP} preserves the triggering reason.
\end{algorithm}

\subsection{Local Policy and Supervision}
\paragraph{Model and inputs.}
S1 uses Qwen3.5-4B (4.5B parameters, including a 0.33B vision encoder) adapted with LoRA (rank $r=64$, $\alpha=128$, dropout $0.05$) on language and vision attention and MLP projections. Visual inputs comprise a $320\times240$ reference view with an optional pixel marker, up to three $160\times120$ recent views, and a $448\times336$ current view, totaling approximately 300 image tokens. Text inputs provide the sub-instruction, the reference view's relative direction, and approximate forward travel and net heading change since the call began. Greedy decoding produces response tokens parsed into one to four outputs (\texttt{FORWARD} at $0.25$\,m, \texttt{LEFT} or \texttt{RIGHT} at $30^\circ$, and an optional final \texttt{DONE} or \texttt{LOST}).

\paragraph{Supervision and deployment.}
Action-chunk supervision uses the deployment input format and optimizes cross-entropy over movement and \texttt{DONE} targets; \texttt{DONE} is therefore a learned completion signal. The current policy has no explicit \texttt{LOST} supervision. Runtime accepts a parsed \texttt{LOST} as an unverified return symbol: when it is reached in the action queue, it ends the current \texttt{ADVANCE} call, consumes no primitive step, and reports \texttt{reason=lost} to S2. It does not establish that the subgoal is unreachable or end the episode. Reliable handback is primarily provided by execution budgets and harness interruption checks, which operate independently of \texttt{LOST}. Call-ending frequencies are reported in \cref{sec:supp_local_budget}.

Auxiliary goal-completion entries are sampled near the final endpoint of the complete route, rather than intermediate subgoal endpoints. They use a separate full-instruction and panorama format (\texttt{ARRIVED} or \texttt{CONTINUE} with direction and range) only as auxiliary training supervision and are disabled at deployment. The merged model is served in bfloat16 on a single RTX 4090\,D GPU per replica.

\paragraph{Local-subgoal task construction.}
Local training tasks align sub-instruction scope with a defined trajectory endpoint. All policy training uses 55 MP3D training scenes, with six additional training scenes reserved for development. Fine-Grained R2R sub-instructions are aligned with 9,597 R2R-CE training trajectories. Non-moving clauses are merged into neighboring clauses, and one to three adjacent segments are joined to form 60,083 local subgoal tasks averaging 3.2, 6.1, and 8.4\,m in length, respectively. A geometric expert follows each task's waypoints and emits \texttt{DONE} within 0.5\,m of its endpoint. Each supervised action-chunk target contains up to four expert outputs, truncated at subgoal completion.

\paragraph{Supervision for execution variability.}
Perturbed starts, noisy actions, and policy-visited states expose S1 to departures from clean expert trajectories. With probability 0.5, the starting pose shifts by up to 0.5\,m and $45^\circ$, and with probability 0.15, the initial heading faces 90--180$^\circ$ away. Expert actions are replaced by random moves with probability 0.1, and half of the reference views face the route from a panorama. DAgger aggregates states visited by earlier policy checkpoints and relabels them with the geometric expert. In addition, obstacle perturbations generate 14,918 rollouts by directing the agent toward nearby walls or furniture before expert recovery.

\begin{figure}[t]
    \centering
    \includegraphics[width=\columnwidth]{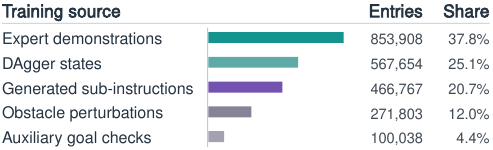}
    \caption{\textbf{Composition of S1 training data.} Of the 2.26M entries, 2.16M are action-chunk examples and 0.10M are auxiliary goal checks. The expert demonstrates 60,083 FG-R2R local tasks with perturbed starts and noisy actions, relabels 36,049 DAgger rollouts, and resumes control after the agent is steered into walls or furniture in 14,918 rollouts. GPT-6.1 Sol writes sub-instructions for 22,539 EnvDrop segments. Training uses each of 33,346 goal-check questions three times. The checks are disabled at deployment. Ordinary-state sampling probabilities are 0.25 for demonstrations, 0.6 and 0.3 for the two DAgger collections, 0.8 for generated sub-instructions, and 0.1 for obstacle perturbations. We retain all completion states, the first two steps, and all post-perturbation states.}
    \label{fig:supp_s1_data}
\end{figure}

\paragraph{Generated sub-instructions and data mixture.}
To match the concise subgoal phrasing generated by S2, GPT-6.1 Sol writes sub-instructions of at most 25 words for short EnvDrop route segments using start, intermediate, and endpoint views plus route geometry. Out of 24,000 segments from 54 training scenes, 22,539 yield accepted pairs with a median length of 3.6\,m. The final training mixture contains 2.16M action-chunk examples and 0.10M auxiliary goal-completion entries (33,346 questions repeated three times). \Cref{fig:supp_s1_data} summarizes the source composition, and no RxR data enter training.

\begin{table*}[t]
    \centering
    \caption{\textbf{Six-stage adaptation schedule.} L and V denote language and vision LoRA modules. Aggregation states use expert relabeling. Entries count sampled action-chunk examples, and each stage additionally includes auxiliary goal-completion supervision.}
    \label{tab:supp_training}
    \footnotesize
    \setlength{\tabcolsep}{4pt}
    \begin{tabular}{@{}clp{0.44\textwidth}rrl@{}}
        \toprule
        Stage & Modules & Supervision and input configuration & Entries & Steps & Learning rate \\
        \midrule
        1 & L & FG-R2R expert trajectories with execution perturbations & 854,247 & 2,800 & $10^{-4}$ \\
        2 & L & Expert data and policy-visited aggregation states & 1,271,457 & 2,400 & $5\!\times\!10^{-5}$ \\
        3 & L & Route-facing reference views with aggregation states & 1,271,118 & 2,800 & $5\!\times\!10^{-5}$ \\
        4 & L & Relative-direction and odometry context with refreshed aggregation states & 1,510,304 & 3,000 & $5\!\times\!10^{-5}$ \\
        5 & L+V & Visual augmentation and sampled expert/aggregation mixture & 1,421,562 & 3,000 & $5\!\times\!10^{-5}$ \\
        6 & L+V & Add generated sub-instructions and obstacle perturbations & 2,160,132 & 3,000 & $5\!\times\!10^{-5}$ \\
        \bottomrule
    \end{tabular}
\end{table*}

\paragraph{Optimization and adaptation schedule.}
The final policy is trained using the six-stage LoRA adaptation schedule in \cref{tab:supp_training}. Optimization minimizes response-token cross-entropy using AdamW ($\beta_1=0.9$, $\beta_2=0.95$), 100 warm-up steps, cosine learning-rate decay, gradient clipping at 1.0, and a global batch size of 128 across eight RTX 4090\,D GPUs. Stages 1--4 adapt the language modules, Stage 5 initializes the language adapters from Stage 4 while adding vision adapters, and Stage 6 jointly updates both. The final mixture retains ordinary expert states with probability 0.25 and displays eligible pixel hints with probability 0.85. Color and crop augmentations are enabled in Stages 5--6.

\section{Evaluation Protocols and Comparison Scope}
\label{sec:supp_protocol}
\paragraph{Simulator and observations.}
For R2R-CE, we use Habitat-sim 0.1.7 with $640\times480$ RGB-D, $79^\circ$ horizontal field of view, 0.88\,m sensor height, 0.10\,m agent radius, 0.25\,m forward steps, $30^\circ$ turns, and sliding enabled. The navigation mesh is recomputed for the agent when loading each scene. Reference paths and goal distances are used solely for offline training and metric computation and are never supplied to the deployed agent. All evaluations use eight concurrent workers, including LoopVLN, the fixed-plan baseline, and the re-evaluated baselines.

\paragraph{Sensor use by component.}
S1 and S2 receive RGB images without depth inputs. The harness uses depth-derived obstacle maps for \texttt{BACKTRACK}, and odometry for route memory and execution checks. \texttt{CLIMB} uses the RGB-selected pixel and view orientation to align its heading, then executes bounded forward motion with odometry-based stall checks; it does not use depth.

\paragraph{Episode sets and headings.}
Full R2R-CE covers all 1,839 val-unseen episodes with official v1-3 headings, and OpenNav-100 uses its distributed headings (\cref{tab:supp_runs}). Uni-LaViRA's 100 R2R-CE episodes include three episodes that overlap with OpenNav-100. Published heading versions remain unspecified when prior works do not report them.

\paragraph{Construction and representativeness of English-1,000.}
We sample the 1,000-episode RxR subset proportionally within scene $\times$ English locale $\times$ reference-length tercile strata. Sampling relies solely on task metadata.

The resulting 1,000 episodes span all 11 validation scenes and closely match the full English distribution, with a maximum scene-share difference of 0.20 percentage points. The route-length analysis retains these sampling strata with tercile boundaries at approximately 9.83 and 17.50\,m (334, 332, and 334 episodes). \Cref{tab:supp_representative} compares standalone S1 metrics extracted from the full 3,669-episode evaluation against the 1,000-episode subset. SR, SPL, OSR, and nDTW differ by at most 0.7 percentage points, showing close agreement for this policy. Uni-LaViRA's separate RxR subset contains 66 en-IN and 34 en-US episodes, while the full multilingual split contains 11,006 episodes.
\begin{table}[t]
    \centering
    \caption{\textbf{RxR English subset and full-set correspondence.} S1 metrics are evaluated from a single full-set rollout and its selected 1,000-episode subset.}
    \label{tab:supp_representative}
    \footnotesize
    \setlength{\tabcolsep}{4pt}
    \begin{tabular}{@{}lrr@{}}
        \toprule
        Property & English-1,000 & English full \\
        \midrule
        Episodes & 1,000 & 3,669 \\
        Scenes & 11 & 11 \\
        en-IN share (\%) & 66.7 & 66.7 \\
        Mean reference length (m) & 14.4 & 14.5 \\
        Multi-floor share (\%) & 19.2 & 19.3 \\
        \midrule
        S1 SR (\%) & 35.2 & 35.5 \\
        S1 SPL (\%) & 30.8 & 31.5 \\
        S1 NE (m) & 7.7 & 7.7 \\
        S1 OSR (\%) & 39.9 & 39.8 \\
        S1 nDTW (\%) & 53.2 & 53.4 \\
        \bottomrule
    \end{tabular}
\end{table}

\paragraph{Published learning-based results.}
Published comparisons retain each method's documented training data, language coverage, evaluation subset, and sensing regime. \mref{tab:trained_results} and the full comparison in \cref{tab:supp_trained_results_full} report original-paper values, with CMA, VLN$\circlearrowright$BERT, and Reborn taken from ETPNav. StreamVLN uses its expanded-data version, and Efficient-VLN uses ScaleVLN-150K. Methods are grouped by sensing regime, and model sizes exclude auxiliary encoders and action heads. MonoDream, Progress-Think, and AwareVLN use their reported zero-shot transfer configurations without RxR training, so their joint-training R2R scores are not mixed into these rows.

The tables distinguish base trajectory counts from sampled training step/clip entries ($s$), with $+$ denoting additional training datasets. Our training mixture contains 2.26M sampled entries constructed from a 55-scene, 9.6k-trajectory base set through local-subgoal construction, generated instructions, DAgger relabeling, and obstacle-recovery rollouts.

\paragraph{Published and re-evaluated agent results.}
The GPT-4o configuration of LaViRA reports 36.0\% SR and 7.93 high-level calls per episode, while its separate grounding module makes 7.50 calls~\cite{Ding2025LaViRA}. Under GPT-6.1 Sol, LaViRA reaches 33.7\% SR with 9.7 high-level calls per episode (\mref{tab:efficiency}). In the extended comparison (\cref{tab:supp_agent_results_full}), R$n$ denotes an author-sampled $n$-episode subset, and US denotes en-US guide instructions. The original HarnessVLN paper uses a 1,000-step budget, whereas our re-evaluation uses the same 500-primitive-action limit as the other methods for a controlled comparison. SpatialAnt pre-explores scenes. For our controlled OpenNav-100 comparisons (\mref{tab:agent_results,tab:efficiency}), CA-Nav, LaViRA, Uni-LaViRA, HarnessVLN, and MIP are all evaluated over three runs using GPT-6.1 Sol at medium reasoning effort as the shared high-level reasoner while preserving each method's prompting and tool pipeline. Re-evaluated scores may differ from published scores because the reasoning backbone and evaluation settings differ from those in the original papers.

\subsection{Physical Robot Deployment and Measurements}
\label{sec:supp_physical}
The Unitree G1 humanoid robot carries an NVIDIA RTX 4060 mobile compute backpack and a head-mounted Intel RealSense D455 RGB-D camera. ROS~2 handles image preprocessing, safety checks, and locomotion control on the robot, while a local GPU server over Wi-Fi hosts S1 and the harness, and S2 is accessed via API. S1 retains its R2R-trained weights without real-world fine-tuning. The harness translates high-level tool calls into robot motion commands and returns refreshed visual observations and execution reports after each call.

The physical evaluation comprises one instruction-following task in each of three indoor environments: a meeting room, a storage area, and a corridor. Each method repeats each task ten times, yielding 90 trials across the three methods. A trial succeeds when the robot stops within 3\,m traversable distance of the target, and NE measures the terminal traversable distance under a 25-minute active-time limit.

All methods are evaluated under a unified accounting protocol. Scene-level SR counts successful trials out of ten, while NE, high-level tool invocations, and active episode time are averaged across all ten trials. Active time covers perception, communication, model inference, and physical motion, excluding initial setup. The S2-call counts in \mref{fig:physical_robot} record high-level reasoner invocations, excluding local S1 chunk predictions and low-level motor commands (not applicable to LightNav-0, which directly predicts trajectories). LightNav-0 does not invoke a high-level reasoning model and has the shortest active episode time in this comparison; LoopVLN's timing advantage is relative to MIP, which requires such calls.

\section{Model and Configuration Analyses}
\label{sec:supp_components}
\paragraph{Recovery support.}
Our decoupled route memory and opening-reading alternatives form an integrated recovery component (\cref{tab:supp_recovery}): memory retains the start anchor and recorded path needed to return and try another interpretation of the opening instruction. Adding route memory alone without opening-reading alternatives yields $68.0\pm1.0\%$ SR and $50.0\%$ SPL, because when an ambiguous opening instruction leads the agent onto an incorrect initial branch, anchor-based backtracking repeatedly retraces within that branch rather than resetting to explore an alternative opening direction. Combining decoupled route memory with opening-reading alternatives resolves this bottleneck and reaches $77.7\pm0.6\%$ mean SR ($60.3\%$ SPL) on OpenNav-100, outperforming the basic harness ($70.0\pm2.0\%$ SR, $56.1\%$ SPL) by 7.7 SR points. The recovery contribution refers to this combined configuration. The qualitative traces in \mref{fig:qualitative} and \cref{fig:supp_1289} illustrate how execution reports trigger panoramic surveys, stored route anchors identify valid return points, and backtracking enables the agent to pursue revised subgoals.

\begin{table}[t]
    \centering
    \caption{\textbf{Recovery configurations on OpenNav-100.} S2 and S1 weights are fixed. The basic harness omits decoupled route memory and opening-reading alternatives while retaining basic execution history and backtracking.}
    \label{tab:supp_recovery}
    \footnotesize
    \setlength{\tabcolsep}{4pt}
    \begin{tabular}{@{}lrrr@{}}
        \toprule
        Configuration & Runs & SR$\uparrow$ & SPL$\uparrow$ \\
        \midrule
        Basic harness & 3 & $70.0\!\pm\!2.0$ & 56.1 \\
        With route memory & 3 & $68.0\!\pm\!1.0$ & 50.0 \\
        With memory and alternatives (full) & 3 & $\boldsymbol{77.7\!\pm\!0.6}$ & \textbf{60.3} \\
        \bottomrule
    \end{tabular}
\end{table}

\paragraph{Reasoning-model substitution.}
The same trained S1 policy and harness interface support diverse closed- and open-weight reasoning backbones without retraining (\cref{tab:supp_models}). For Gemini 4 Argon, normalized pixel coordinates (0--1000) are converted to image coordinates while keeping the language interface unchanged, achieving $76.0\pm3.6\%$ SR.

\begin{table}[t]
    \centering
    \caption{\textbf{S2 backbone substitutions on OpenNav-100.} All rows reuse the exact same S1 weights without retraining.}
    \label{tab:supp_models}
    \footnotesize
    \setlength{\tabcolsep}{4pt}
    \begin{tabular}{@{}lrrr@{}}
        \toprule
        S2 backbone & Runs & SR$\uparrow$ & SPL$\uparrow$ \\
        \midrule
        GPT-6.1 Sol & 3 & $\boldsymbol{77.7\!\pm\!0.6}$ & \textbf{60.3} \\
        Gemini 4 Argon & 3 & $76.0\!\pm\!3.6$ & 58.9 \\
        GPT-5.5 & 3 & $58.3\!\pm\!1.5$ & 42.1 \\
        Qwen3.5-397B-A17B & 3 & $52.0\!\pm\!2.0$ & 35.7 \\
        \bottomrule
    \end{tabular}
\end{table}

\paragraph{Oracle-guided local execution.}
We estimate a reference-guided upper bound by replacing S2 with a reference-path oracle while keeping S1 and the execution harness unchanged (\cref{tab:supp_oracle}). The oracle issues the next unfinished FG-R2R sub-instruction~\cite{Hong2020FGR2R}, from the same instruction source used for S1 supervision, and marks the farthest visible reference waypoint within that clause up to 5\,m ahead. It redirects the agent whenever it deviates more than 2.5\,m from the reference path, invokes \texttt{SURVEY} when no waypoint is visible, and calls \texttt{ARRIVE} within 1.5\,m of the goal. Under these oracle conditions, our 4B S1 policy and harness achieve $96.0\%$ SR and $75.9\%$ SPL on OpenNav-100. This result is an upper bound with reference-path correction and goal-aware stopping, rather than standalone S1 performance; it suggests that high-level subgoal selection accounts for much of the remaining failure, rather than local execution.

\begin{table}[t]
    \centering
    \caption{\textbf{Oracle-guided local execution on OpenNav-100.} LoopVLN results are from its best evaluation (highest SR, then SPL). All rows share executor weights. The oracle uses evaluation-only reference paths to provide upper-bound subgoal grounding.}
    \label{tab:supp_oracle}
    \footnotesize
    \setlength{\tabcolsep}{4pt}
    \begin{tabular}{@{}lrrrr@{}}
        \toprule
        High-level control & SR$\uparrow$ & SPL$\uparrow$ & OSR$\uparrow$ & NE$\downarrow$ \\
        \midrule
        None (S1 only) & 43.0 & 40.4 & 47.0 & 5.6 \\
        GPT-6.1 Sol (LoopVLN) & 78.0 & 61.3 & 83.0 & 3.5 \\
        Oracle sub-instructions & \textbf{96.0} & \textbf{75.9} & \textbf{97.0} & \textbf{1.2} \\
        \bottomrule
    \end{tabular}
\end{table}

\paragraph{Executor scale and serving efficiency.}
We compare 2B, 4B, and 9B S1 backbones across standalone R2R-CE navigation, complete LoopVLN performance on OpenNav-100, and GPU serving footprint (\cref{tab:supp_s1_scale}).

\begin{table}[t]
    \centering
    \caption{\textbf{Executor scale and efficiency.} S1 only: full R2R-CE val-unseen (1,839 episodes). LoopVLN: OpenNav-100 with GPT-6.1 Sol, where the 4B entry reports its best evaluation (highest SR, then SPL). S2: mean high-level decisions per episode.}
    \label{tab:supp_s1_scale}
    \footnotesize
    \setlength{\tabcolsep}{4pt}
    \begin{tabular}{@{}lrrrrr@{}}
        \toprule
        & \multicolumn{2}{c}{S1 only} & \multicolumn{3}{c}{LoopVLN} \\
        \cmidrule(lr){2-3}\cmidrule(l){4-6}
        S1 backbone & SR$\uparrow$ & SPL$\uparrow$ & SR$\uparrow$ & SPL$\uparrow$ & S2 \\
        \midrule
        Qwen3.5-2B & 38.1 & 35.5 & 74.0 & 54.6 & 7.6 \\
        Qwen3.5-4B (ours) & \textbf{44.8} & \textbf{42.1} & \textbf{78.0} & \textbf{61.3} & \textbf{6.6} \\
        Qwen3.5-9B & 44.4 & 42.0 & 73.0 & 56.9 & 7.1 \\
        \bottomrule
    \end{tabular}
\end{table}

These results do not support a monotonic benefit from increasing executor size. We select the 4B model by jointly considering complete-system accuracy and deployment cost: it achieves $78.0\%$ SR and $61.3\%$ SPL on OpenNav-100 and requires 9.6\,GiB of peak VRAM, compared with 18.7\,GiB for the 9B model, fitting deployment on a 24\,GB GPU.

\section{Per-Run Navigation Results}
\label{sec:supp_runs}
\Cref{tab:supp_runs} reports all three runs for six systems on OpenNav-100 and for LoopVLN on the RxR-CE English-100 subset. LoopVLN's three-run aggregate on Uni-LaViRA's separate 100-episode R2R-CE set is reported in \mref{tab:agent_results}; per-run entries for that set are not included here. On OpenNav-100, the median episode time in every LoopVLN run (62.2--72.2\,s) is lower than in every run of the five comparison baselines (159.8--1,033.4\,s).
\begin{table*}[t]
    \centering
    \caption{\textbf{Per-run navigation results.} Rates and nDTW are percentages, and NE is in meters. Decisions and local predictions are per-episode means. Time is the median episode duration in each run. The mean row averages these medians. SR is summarized as mean $\pm$ sample SD. Dashes indicate unreported values.}
    \label{tab:supp_runs}
    \small
    \setlength{\tabcolsep}{4pt}
    \begin{tabular}{@{}llrrrrrrrr@{}}
        \toprule
        Method & Run & SR$\uparrow$ & SPL$\uparrow$ & OSR$\uparrow$ & NE$\downarrow$ & nDTW$\uparrow$ & Decisions & Local predictions & Time (s) \\
        \midrule
        \multicolumn{10}{@{}l}{\emph{OpenNav-100}} \\
        CA-Nav & 1 & 29.0 & 11.7 & 50.0 & 7.5 & 15.0 & 1.0 & -- & 164.3 \\
         & 2 & 30.0 & 11.3 & 53.0 & 7.6 & 15.7 & 1.0 & -- & 159.8 \\
         & 3 & 30.0 & 11.5 & 52.0 & 7.6 & 15.4 & 1.0 & -- & 161.0 \\
         & Mean & $29.7\!\pm\!0.6$ & 11.5 & 51.7 & 7.6 & 15.3 & \textbf{1.0} & -- & 161.7 \\
        \addlinespace[2pt]
        LaViRA & 1 & 32.0 & 29.4 & 36.0 & 5.9 & 58.0 & 9.5 & 10.2 & 611.7 \\
         & 2 & 34.0 & 30.4 & 39.0 & 5.7 & 56.9 & 9.8 & 9.8 & 626.3 \\
         & 3 & 35.0 & 29.8 & 37.0 & 5.8 & 57.4 & 9.7 & 9.5 & 617.5 \\
         & Mean & $33.7\!\pm\!1.5$ & 29.9 & 37.3 & 5.8 & 57.4 & 9.7 & 9.8 & 618.5 \\
        \addlinespace[2pt]
        Uni-LaViRA & 1 & 70.0 & 51.3 & 81.0 & 3.9 & 59.3 & 13.2 & 9.8 & 669.4 \\
         & 2 & 67.0 & 51.9 & 78.0 & 3.8 & 58.8 & 12.8 & 10.5 & 652.8 \\
         & 3 & 71.0 & 51.7 & 79.0 & 3.9 & 59.7 & 13.0 & 9.7 & 658.4 \\
         & Mean & $69.3\!\pm\!2.1$ & 51.6 & 79.3 & 3.9 & 59.3 & 13.0 & 10.0 & 660.2 \\
        \addlinespace[2pt]
        HarnessVLN & 1 & 71.0 & 53.2 & 82.0 & 3.7 & 60.5 & 22.8 & -- & 591.7 \\
         & 2 & 71.0 & 51.9 & 79.0 & 3.9 & 59.6 & 22.1 & -- & 602.6 \\
         & 3 & 73.0 & 52.5 & 80.0 & 3.8 & 60.3 & 22.4 & -- & 594.3 \\
         & Mean & $71.7\!\pm\!1.2$ & 52.5 & 80.3 & 3.8 & 60.2 & 22.4 & -- & 596.2 \\
        \addlinespace[2pt]
        MIP & 1 & 59.0 & 51.0 & 70.0 & 5.3 & 60.0 & 28.5 & -- & 1,033.4 \\
         & 2 & 60.0 & 51.3 & 68.0 & 5.6 & 60.5 & 31.8 & -- & 709.9 \\
         & 3 & 65.0 & 56.3 & 70.0 & 5.4 & 61.5 & 31.6 & -- & 652.9 \\
         & Mean & $61.3\!\pm\!3.2$ & 52.8 & 69.3 & 5.4 & 60.6 & 30.6 & -- & 798.7 \\
        \addlinespace[2pt]
        LoopVLN & 1 & 77.0 & 60.2 & 86.0 & 3.4 & 61.9 & 7.3 & 24.1 & 72.2 \\
         & 2 & 78.0 & 59.3 & 85.0 & 3.3 & 60.6 & 6.6 & 22.1 & 66.0 \\
         & 3 & 78.0 & 61.3 & 83.0 & 3.5 & 64.9 & 6.6 & 21.1 & 62.2 \\
         & Mean & $\boldsymbol{77.7\!\pm\!0.6}$ & \textbf{60.3} & \textbf{84.7} & \textbf{3.4} & \textbf{62.5} & 6.9 & 22.4 & \textbf{66.8} \\
        \midrule
        \multicolumn{10}{@{}l}{\emph{RxR-CE, Uni-LaViRA's 100 English episodes}} \\
        LoopVLN & 1 & 68.0 & 47.3 & 79.0 & 3.7 & 64.9 & 9.7 & 30.4 & 140.5 \\
         & 2 & 71.0 & 49.8 & 76.0 & 4.4 & 59.9 & 10.8 & 33.4 & 152.7 \\
         & 3 & 78.0 & 54.7 & 81.0 & 3.0 & 68.5 & 9.1 & 29.1 & 182.9 \\
         & Mean & $\boldsymbol{72.3\!\pm\!5.1}$ & \textbf{50.6} & \textbf{78.7} & \textbf{3.7} & \textbf{64.4} & \textbf{9.9} & 31.0 & 158.7 \\
        \bottomrule
    \end{tabular}
\end{table*}

\section{Online Control and Inference Resources}
\label{sec:supp_fixed_efficiency}
\paragraph{Static clause segmentation.}
On full R2R-CE, sequentially executing rule-split instruction clauses with standalone S1 yields $37.5\%$ SR, compared with $44.8\%$ when S1 receives the full instruction directly. Static text segmentation alone therefore fails to reproduce LoopVLN's gains.

\paragraph{Fixed-plan protocol.}
To further isolate online high-level replanning from local closed-loop execution, the fixed-plan baseline generates an initial sequence of at most 20 sub-instructions once from the starting panorama using GPT-6.1 Sol, allowing a pixel marker only on the first subgoal. S1 then executes each subgoal sequentially with refreshed visual observations and local stall guards, advancing to the next clause upon \texttt{DONE} or a local interruption and stopping via \texttt{ARRIVE} after the final clause. Subsequent high-level replanning, active surveys, and backtracking are disabled.

\begin{figure*}[t]
\centering
\includegraphics[width=\textwidth]{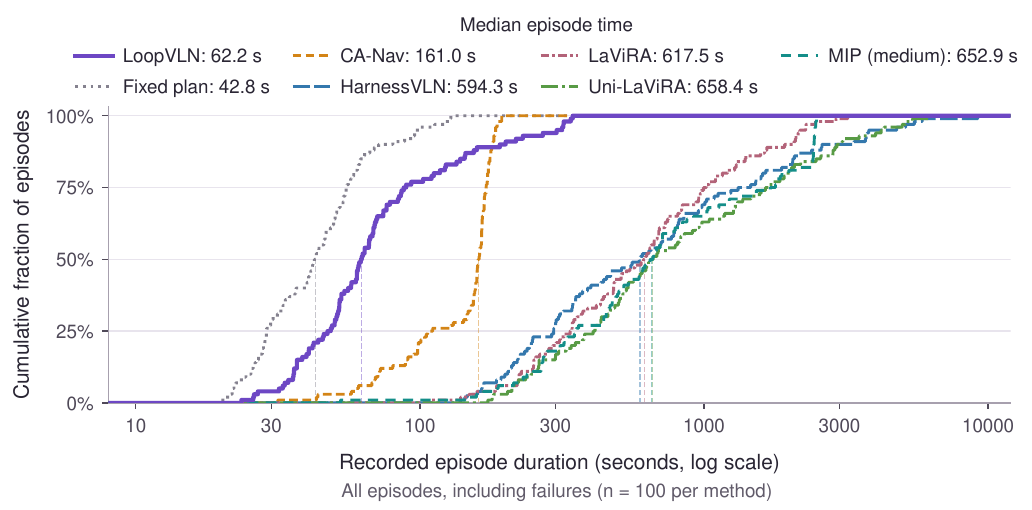}
\caption{\textbf{Recorded episode-time distributions on OpenNav-100.} Each curve covers all 100 episodes, including failures, for the runs in \cref{tab:supp_measured_efficiency}. Times span episode start through finalization, and the legend lists each median duration (\cref{sec:supp_fixed_efficiency}).}
\label{fig:supp_inference_time}
\end{figure*}

\paragraph{Navigation and resource measurements.}
\Cref{tab:supp_measured_efficiency} reports navigation outcomes and resource use for seven systems on OpenNav-100. \Cref{fig:supp_inference_time} shows their episode-duration distributions. For three-run averages, see \mref{tab:efficiency}.

\begin{table*}[t]
    \centering
    \caption{\textbf{Navigation performance and resource use on OpenNav-100.} The fixed plan ran once; all other methods use run~3 from \cref{tab:supp_runs}. Decisions, local predictions, and API costs are means per episode.}
    \label{tab:supp_measured_efficiency}
    \footnotesize
    \setlength{\tabcolsep}{4pt}
    \begin{tabular}{@{}lrrrrrrr@{}}
        \toprule
        Metric & Fixed plan & CA-Nav & LaViRA & Uni-LaViRA & HarnessVLN & MIP & LoopVLN \\
        \midrule
        SR / SPL (\%) & 44.0 / 38.7 & 30.0 / 11.5 & 35.0 / 29.8 & 71.0 / 51.7 & 73.0 / 52.5 & 65.0 / 56.3 & \textbf{78.0} / \textbf{61.3} \\
        High-level decisions & 1.0 & 1.0 & 9.7 & 13.0 & 22.4 & 31.6 & 6.6 \\
        Local policy calls & 24.2 & 0.0 & 9.5 & 9.7 & 0.0 & 0.0 & 21.1 \\
        Time, mean (s) & 47.3 & 143.9 & 805.7 & 1,246.9 & 1,146.0 & 1,002.8 & 89.0 \\
        Time, median (s) & 42.8 & 161.0 & 617.5 & 658.4 & 594.3 & 652.9 & 62.2 \\
        Time, 90th percentile (s) & 71.5 & 179.8 & 1,920.9 & 2,934.9 & 2,601.8 & 2,435.6 & 191.1 \\
        Cached input (\%) & 3.0 & 0.0 & 2.4 & 1.9 & 0.5 & 95.3 & 2.5 \\
        Estimated API-token cost (US cents) & 1.2 & 0.5 & 8.9 & 38.1 & 36.0 & 4.4 & 7.0 \\
        \bottomrule
    \end{tabular}
\end{table*}

\paragraph{Timing and resources.}
Episode duration measures wall-clock time from episode start through termination, excluding initial model loading and simulator scene resets. This resource comparison uses identical episode lists and starting poses, with eight concurrent workers for every method. High-level decision counts exclude transport retries and format re-asks (664 main decisions and two re-asks across the 100 episodes, alongside 2,110 local S1 predictions).

\paragraph{API token accounting.}
API costs in \cref{tab:supp_measured_efficiency} are computed from recorded uncached-input, cached-input, and output tokens at GPT-6.1 Sol list prices (\$2.00, \$0.10, and \$10.00 per million tokens, respectively), excluding local GPU serving. MIP's slowly changing prompts permit a 95.3\% cached-input share, whereas LoopVLN supplies refreshed panoramas and execution reports at each decision and has a 2.5\% cached-input share. Fewer high-level decisions therefore do not necessarily imply lower API-token cost. Our efficiency comparison concerns high-level VLM calls and median episode latency, not total model invocations or combined API and local-GPU computational cost.

\section{Execution and Tool Ablations}
\label{sec:supp_new_ablations}
These studies evaluate local execution budgets, navigation tools, and visual hints under a shared evaluation protocol. Unless stated otherwise, each ablation variant uses one run on the same OpenNav-100 episodes and starting headings with GPT-6.1 Sol, identical S1 weights, a shared codebase, and eight concurrent workers. Across \mref{tab:ablations,tab:executor_feedback} and \cref{tab:supp_chunk_budget,tab:supp_tool_ablations,tab:supp_input_effort}, the shared full-system control corresponds to run~3 in \cref{tab:supp_runs} ($78.0\%$ SR, $61.3\%$ SPL, and \$0.070 API cost per episode). VLM calls in \mref{tab:ablations,tab:executor_feedback} and \cref{tab:supp_chunk_budget,tab:supp_input_effort} count high-level decisions and exclude corrective re-asks. API costs are computed from logged token usage at the model's list price and exclude local GPU serving.

\paragraph{Generalist-executor comparison.}
Zero-shot GPT-6.1 Sol at low reasoning effort replaces S1 local prediction, including the final arrival approach, using identical input images, prompts, and action-chunk formatting (\mref{tab:executor_feedback}).

\subsection{Local Execution Budget}
\label{sec:supp_local_budget}
\begin{table}[t]
    \centering
    \caption{\textbf{Budget per \texttt{ADVANCE} call on OpenNav-100.} Four-action equivalents denote budget units rather than prediction counts, as each prediction still outputs up to four tokens. The 48-action control is run~3. VLM calls and API cost (US cents) are means per episode.}
    \label{tab:supp_chunk_budget}
    \footnotesize
    \setlength{\tabcolsep}{3pt}
    \begin{tabular}{@{}rrrrrr@{}}
        \toprule
        \shortstack{Action\\limit} & \shortstack{Four-action\\equivalent} & SR$\uparrow$ & SPL$\uparrow$ & VLM calls$\downarrow$ & Cost$\downarrow$ \\
        \midrule
        4 & 1 & 63.0 & 53.0 & 19.6 & 22.0 \\
        16 & 4 & 77.0 & \textbf{61.5} & 8.4 & 9.2 \\
        32 & 8 & 75.0 & 60.0 & \textbf{6.1} & \textbf{6.6} \\
        \textbf{48} & \textbf{12} & \textbf{78.0} & 61.3 & 6.6 & 7.0 \\
        \bottomrule
    \end{tabular}
\end{table}

\paragraph{Sustained local execution.}
\Cref{tab:supp_chunk_budget} varies the primitive-action limit within each \texttt{ADVANCE} call from 4 to 48 while retaining predictions of up to four outputs per chunk. S2 is informed of the corresponding execution allowance in its prompt. Budgets of 16--48 actions yield $75.0$--$78.0\%$ SR, compared with $63.0\%$ for four actions, and reduce high-level VLM calls by approximately $57$--$69\%$ under the shared visual-refresh mechanism. The three larger budgets differ by at most 3.0 SR points, and performance is not monotonic in budget size.

\paragraph{Default execution budget.}
The 48-action allowance is an upper bound rather than a fixed step count: $76.2\%$ of \texttt{ADVANCE} calls terminate via S1's \texttt{DONE} signal, $9.9\%$ exhaust the budget, and the remaining $13.9\%$ return through \texttt{LOST} or harness interruptions. These early-return mechanisms allow local execution to finish before the action limit.

\subsection{Navigation Tools}
\begin{table}[t]
    \centering
    \caption{\textbf{Navigation-tool ablations.} The OpenNav-100 control reports the best LoopVLN result (highest SR, then SPL). Multi-floor rows use the 261 R2R-CE val-unseen episodes whose reference path or goal changes elevation by more than 1\,m.}
    \label{tab:supp_tool_ablations}
    \footnotesize
    \setlength{\tabcolsep}{5pt}
    \begin{tabular}{@{}lrr@{}}
        \toprule
        Configuration & SR$\uparrow$ & SPL$\uparrow$ \\
        \midrule
        \multicolumn{3}{@{}l}{\emph{OpenNav-100}} \\
        Full system & \textbf{78.0} & \textbf{61.3} \\
        Without \texttt{SURVEY} & 63.0 & 44.3 \\
        Without \texttt{BACKTRACK} & 70.0 & 56.9 \\
        \midrule
        \multicolumn{3}{@{}l}{\emph{Multi-floor R2R-CE (261 episodes)}} \\
        With \texttt{CLIMB} (reference) & \textbf{72.4} & \textbf{50.2} \\
        Without \texttt{CLIMB} & 70.9 & 48.2 \\
        \bottomrule
    \end{tabular}
\end{table}

\paragraph{Observation and recovery.}
Active panoramic observation and route retracing provide complementary navigation capabilities (\cref{tab:supp_tool_ablations}). Removing \texttt{SURVEY} while retaining the initial starting panorama reduces SR from $78.0\%$ to $63.0\%$ and SPL from $61.3\%$ to $44.3\%$, indicating the importance of acquiring fresh panoramic views at decision points to resolve spatial ambiguity. Removing \texttt{BACKTRACK} lowers SR to $70.0\%$ and SPL to $56.9\%$, as the agent can no longer retrace its path to confirmed progress anchors or return to the start to try alternative opening readings.

\paragraph{Stair traversal.}
We evaluate \texttt{CLIMB} on the 261 multi-floor R2R-CE episodes whose reference path or goal changes elevation by more than 1\,m. With \texttt{CLIMB}, LoopVLN achieves $72.4\%$ SR and $50.2\%$ SPL, compared with $70.9\%$ SR and $48.2\%$ SPL without it. In this single-run comparison, the 1.5-point SR difference corresponds to approximately four additional successful episodes; SPL differs by 2.0 points. We therefore treat \texttt{CLIMB} as a convenience routine for stair segments, rather than a major source of the system's accuracy gains.
\begin{figure*}[t]
    \centering
    \includegraphics[width=.65\textwidth]{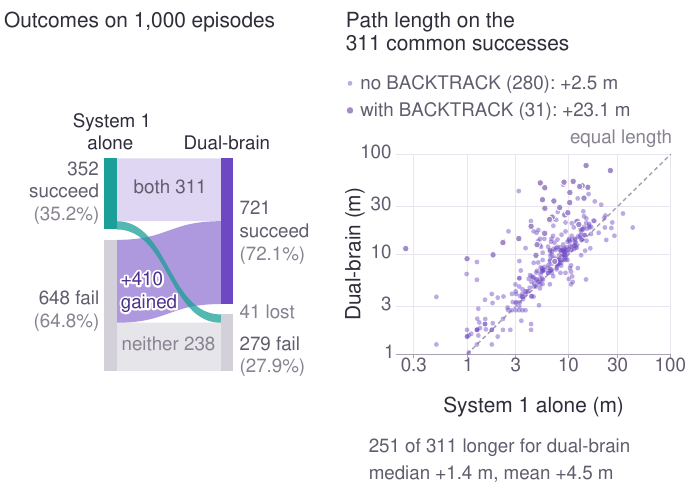}
    \caption{\textbf{Task completion and path efficiency on RxR-CE English-1,000.} The figure labels ``System 1 alone'' and ``Dual-brain'' correspond to ``S1 only'' and ``LoopVLN,'' respectively. Left: paired episode outcomes. Right: traveled 3D path length on the 311 shared successes (logarithmic axes with dashed equal-length diagonal), where highlighted points indicate episodes containing a \texttt{BACKTRACK} call.}
    \label{fig:supp_rxr_efficiency}
\end{figure*}

\subsection{Visual Localization Hints}
\begin{table}[t]
    \centering
    \caption{\textbf{Visual hints on OpenNav-100.} The control is the best LoopVLN result (highest SR, then SPL). VLM calls and API cost (US cents) are means per episode.}
    \label{tab:supp_input_effort}
    \footnotesize
    \setlength{\tabcolsep}{3pt}
    \begin{tabular}{@{}lrrrr@{}}
        \toprule
        Configuration & SR$\uparrow$ & SPL$\uparrow$ & VLM calls$\downarrow$ & Cost$\downarrow$ \\
        \midrule
        Full system & \textbf{78.0} & \textbf{61.3} & \textbf{6.6} & 7.0 \\
        No \texttt{ADVANCE} pixel hint & 68.0 & 55.3 & 7.0 & \textbf{5.6} \\
        \bottomrule
    \end{tabular}
\end{table}

\paragraph{Visual localization hints.}
Withholding the pixel marker from S1 during \texttt{ADVANCE} reduces SR from $78.0\%$ to $68.0\%$ and SPL from $61.3\%$ to $55.3\%$ (\cref{tab:supp_input_effort}), while keeping S2 and \texttt{ARRIVE} inputs unchanged. This 10.0-point drop suggests that anchoring language subgoals with a visual pixel target helps S1 disambiguate doors, hallways, and landmarks as the camera view shifts.

\section{Path Efficiency on RxR-CE English-1,000}
\label{sec:supp_rxr_efficiency}
Task completion and path efficiency among successful episodes contribute separately to aggregate SPL on English-1,000. For initial geodesic distance $L_i$, traveled 3D path length $P_i$, and binary success indicator $S_i$, per-episode path efficiency and aggregate SPL satisfy
\[
\begin{aligned}
  e_i &= \frac{L_i}{\max(L_i,P_i)}, \\
  \mathrm{SPL} &= \mathrm{SR}\,\mathbb{E}[e_i\mid S_i=1].
\end{aligned}
\]
Consequently, an increase in aggregate SPL reflects both newly solved episodes and the path efficiency of shared successes.

LoopVLN achieves $48.5\%$ SPL on English-1,000, compared with $30.8\%$ for standalone S1, a gain of 17.7 points (\mref{tab:trained_results}). In the paired outcomes shown in \cref{fig:supp_rxr_efficiency}, LoopVLN succeeds on 410 episodes that S1 fails and fails on 41 episodes that S1 completes. Across the 311 episodes that both methods complete, mean traveled path length is 12.32\,m for LoopVLN and 7.77\,m for S1.

Of these 311 shared successes, 31 contain an explicit \texttt{BACKTRACK} call and have a mean excess path length of 23.1\,m relative to S1; the remaining 280 average 2.5\,m of excess travel. Using these rounded group means, the two groups contribute approximately 716\,m and 700\,m, respectively, to the roughly 1,416\,m total excess. This groups episodes by tool use; it does not attribute all travel in the first group to \texttt{BACKTRACK}. Thus, explicit backtracking accounts for only part of the path-efficiency gap. The lower path efficiency is associated with route disambiguation and conservative endpoint refinement: many corrections are executed through \texttt{ADVANCE} before or after \texttt{SURVEY}, and substantial movement continues after the agent first enters the success region. \texttt{SURVEY} itself rotates in place and adds no translational path length.

\FloatBarrier
\section{Trajectory-Level Failure Analysis}
\label{sec:supp_failures}
\begin{figure*}[!t]
\centering
\includegraphics[width=\textwidth]{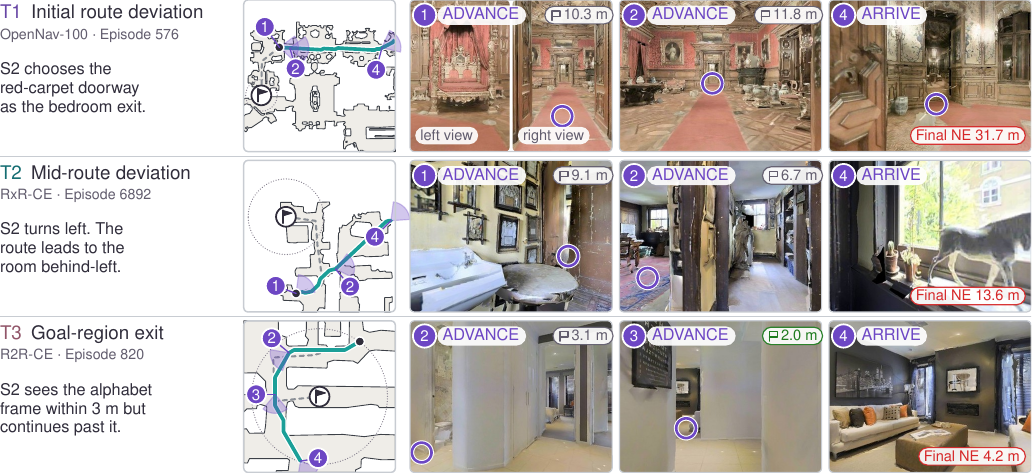}
\caption{\textbf{Illustrative navigation failure modes.} Numbered views correspond to decisions on each trajectory. In T1, S2 marks the bedroom exit as completed after taking the wrong doorway. In T2, the first segment follows the route, but a later turn ends at a window. In T3, S2 judges the robot to be outside the entrance at 2.0\,m from the goal and sends it into the next room. Aggregate frequencies on RxR English-100 appear in \cref{sec:supp_failures}.}
\label{fig:failures}
\end{figure*}

\Cref{fig:failures} illustrates three representative navigation failure modes in recorded trajectories: initial route deviation (T1), mid-route deviation (T2), and entering the 3\,m goal region before terminating outside it (T3).

We evaluate each of the 100 English route instructions three times (\cref{tab:supp_runs}). Of the 300 navigation attempts, 83 fail. We classify these failures using reference paths and goal distances available only for evaluation. Defining route progress as the farthest point reached within 2\,m horizontal projection of the reference path normalized by reference-path length, we assign each failure to the first matching category below:
\begin{enumerate}
    \item \textbf{T3: Goal-region exit (23\%, 19/83).} The agent enters the 3\,m success radius of the goal but terminates outside it via \texttt{ARRIVE} or budget exhaustion.
    \item \textbf{Multi-floor routes (27\%, 22/83).} The reference trajectory spans more than 1\,m in vertical elevation change.
    \item \textbf{T1: Initial route deviation (0\%, 0/83).} Route progress remains below 0.25 and the first \texttt{ADVANCE} call increases geodesic distance to the goal.
    \item \textbf{T2: Mid-route deviation (30\%, 25/83).} Route progress falls within $[0.25,0.75)$ before the agent diverges from the reference path.
    \item \textbf{Other (20\%, 17/83).} Remaining failures, including late-stage deviations ($\geq 0.75$ progress without entering the 3\,m goal radius) and early stalls whose initial movement reduced goal distance.
\end{enumerate}
Mid-route deviations ($30\%$) and multi-floor routes ($27\%$) represent the two largest failure categories. None of the 83 failures met the T1 criterion (0/83).

\section{Qualitative Evaluation of Tool Use}
\label{sec:supp_episodes}
\begin{figure*}[!t]
    \centering
    \includegraphics[width=0.96\textwidth]{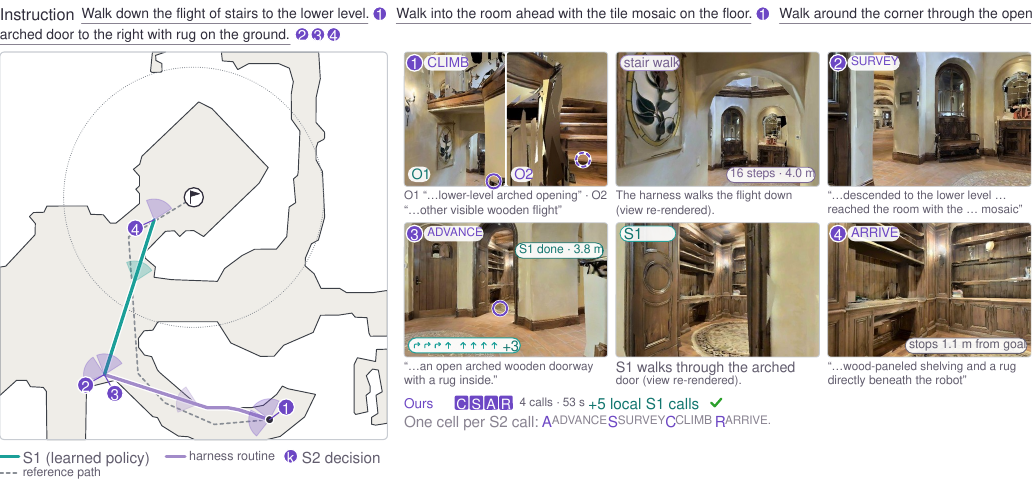}
    \caption{\textbf{Stair traversal to a lower floor (OpenNav-100).} S2 interprets the opening instruction as descending the stairs (O1) and invokes \texttt{CLIMB}, where the harness executes 16 forward steps covering approximately 4.0\,m. On the lower floor, a panoramic \texttt{SURVEY} precedes S1 closed-loop movement through the right-hand arched doorway.}
    \label{fig:supp_330}
\end{figure*}
\begin{figure*}[!t]
    \centering
    \includegraphics[width=0.96\textwidth]{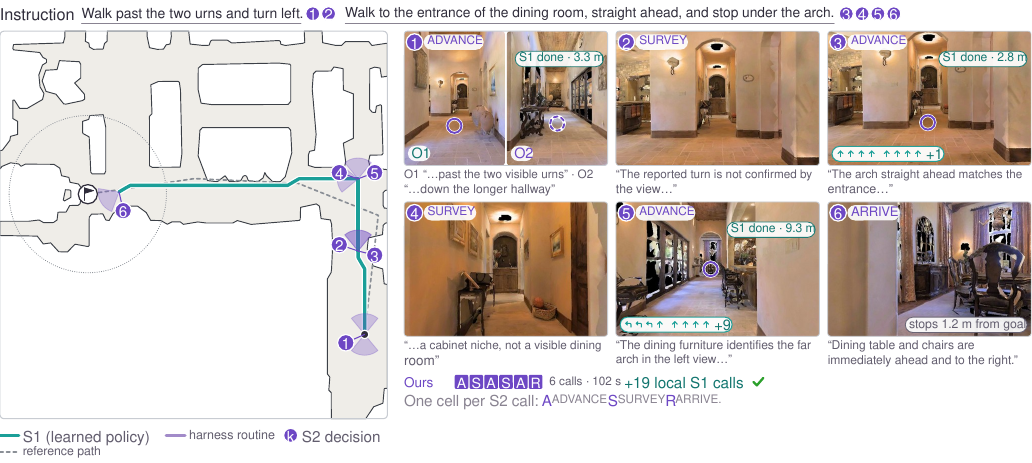}
    \caption{\textbf{Active survey disambiguates an archway (R2R-CE).} After passing the urns and turning left, S2 approaches the archway straight ahead. A \texttt{SURVEY} reveals a cabinet niche rather than a dining room, prompting S2 to select the farther arch showing dining furniture in the left view and complete the 9.3\,m traversal in a single \texttt{ADVANCE} call.}
    \label{fig:supp_579}
\end{figure*}
\begin{figure*}[!t]
    \centering
    \includegraphics[width=0.96\textwidth]{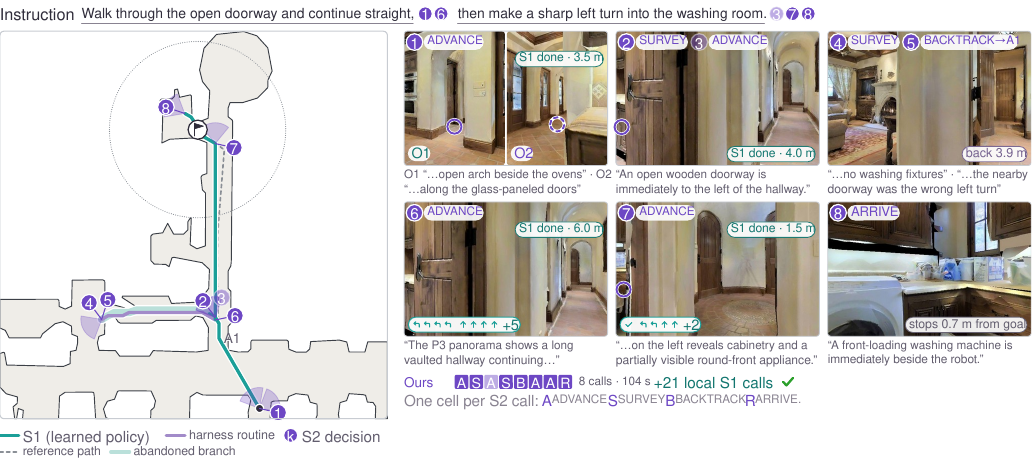}
    \caption{\textbf{Backtracking to a progress anchor (R2R-CE).} S2 initially takes the first left doorway as the instructed sharp turn. When a \texttt{SURVEY} reveals no washing-room fixtures, S2 invokes \texttt{BACKTRACK} to return to progress anchor A1 (marking the departed branch as abandoned in pale teal) and continues along the vaulted hallway to the washing room.}
    \label{fig:supp_1289}
\end{figure*}
\begin{figure*}[!t]
    \centering
    \includegraphics[width=0.96\textwidth]{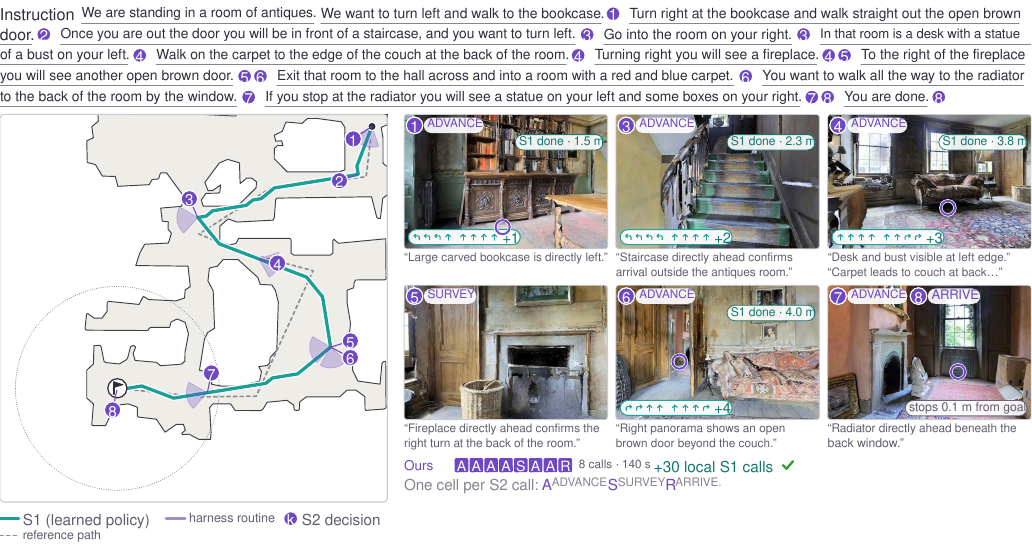}
    \caption{\textbf{Following a 168-word instruction (RxR-CE).} S2 decomposes a thirteen-sentence instruction into six sequential \texttt{ADVANCE} subgoals, invokes \texttt{SURVEY} to locate the doorway beside the fireplace, and stops 0.06\,m from the goal in eight high-level decisions.}
    \label{fig:supp_1914}
\end{figure*}
\begin{figure*}[!t]
    \centering
    \includegraphics[width=0.96\textwidth]{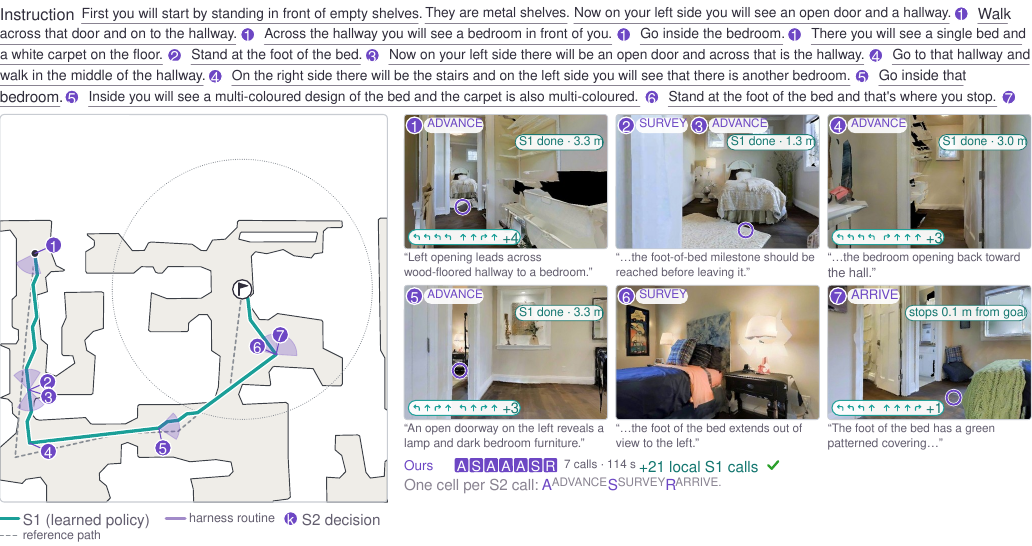}
    \caption{\textbf{Pixel-conditioned final approach with \texttt{ARRIVE} (RxR-CE).} Inside the second bedroom, the forward view faces the head of the bed rather than its foot. S2 calls \texttt{SURVEY}, invokes \texttt{ARRIVE} with a pixel target on the foot of the bed in the left view, and triggers a bounded 1.75\,m S1 approach that stops 0.10\,m from the goal.}
    \label{fig:supp_9121}
\end{figure*}

The five qualitative episodes in \cref{fig:supp_330,fig:supp_579,fig:supp_1289,fig:supp_1914,fig:supp_9121} complement \mref{fig:qualitative} by illustrating stair traversal, survey-guided disambiguation, anchor-based backtracking, long-horizon instruction following (168 words), and pixel-conditioned final arrival. Path colors distinguish S1 execution from geometric harness routines, and numbered markers correspond to S2 decisions.

\clearpage
\twocolumn[
\begin{minipage}{\textwidth}
\section{Extended Benchmark Comparisons}
\label{sec:supp_full_comparisons}
\Cref{tab:supp_agent_results_full,tab:supp_trained_results_full} provide extended comparisons underlying the representative selections in \mref{tab:agent_results,tab:trained_results}. Systems are grouped by evaluation split or sensing regime alongside their training-data scope and navigation metrics. Published baselines retain their reported evaluation protocols, which are detailed in \cref{sec:supp_protocol}.

\begingroup
    \centering
    \captionsetup{hypcap=false}
    \captionof{table}{\textbf{Extended comparison with agentic navigation systems.} Published scores are grouped by evaluation set. LoopVLN combines an R2R-trained local policy with a frozen reasoner, while published results provide system-level context under their reported protocols. O: OpenNav-100, U: Uni-LaViRA's 100 episodes, F: full split, R$n$: author-sampled $n$ episodes, E/A: English/all languages, and US: en-US. Bold identifies LoopVLN entries, not column-wise best scores. Protocol and source details are provided in \cref{sec:supp_protocol}. Dashes indicate unreported values.}
    \label{tab:supp_agent_results_full}
    \footnotesize
    \setlength{\tabcolsep}{2.65pt}
    \begin{tabular}{@{}llcrrrrcrrrr@{}}
        \toprule
        & & \multicolumn{5}{c}{R2R-CE val-unseen} & \multicolumn{5}{c}{RxR-CE val-unseen} \\
        \cmidrule(lr){3-7}\cmidrule(l){8-12}
        Method & Reasoning model & Set & NE$\downarrow$ & OSR$\uparrow$ & SR$\uparrow$ & SPL$\uparrow$ & Set & NE$\downarrow$ & SR$\uparrow$ & SPL$\uparrow$ & nDTW$\uparrow$ \\
        \midrule
        \multicolumn{12}{@{}l}{\emph{Published results on Open-Nav's 100 R2R-CE episodes}} \\
        Open-Nav~\cite{Qiao2024OpenNav} & GPT-4 & O & 6.7 & 23.0 & 19.0 & 16.1 & -- & -- & -- & -- & -- \\
        SmartWay~\cite{SmartWay2025} & GPT-4o & O & 7.0 & 51.0 & 29.0 & 22.5 & -- & -- & -- & -- & -- \\
        Three-Step Nav~\cite{ThreeStepNav2026} & GPT-5 & O & 5.9 & 39.0 & 34.0 & 29.1 & R100$_\text{E}$ & 9.2 & 22.0 & 16.1 & 45.7 \\
        STRIDER~\cite{STRIDER2025} & GPT-4o / Qwen-VL-Max & O & 6.9 & 39.0 & 35.0 & 30.3 & -- & 11.2 & 21.2 & 9.6 & 30.1 \\
        LaViRA~\cite{Ding2025LaViRA} & GPT-4o / Qwen2.5-VL-32B & O & 6.4 & 43.3 & $36.0\!\pm\!1.7$ & 28.3 & -- & -- & -- & -- & -- \\
        LaViRA~\cite{Ding2025LaViRA} & Gemini-2.5-Pro / Qwen2.5-VL-32B & O & 6.5 & 48.7 & $38.3\!\pm\!0.6$ & 28.3 & -- & -- & -- & -- & -- \\
        C$^2$Nav~\cite{C2Nav2026} & GPT-5.5 & O & 7.2 & 54.0 & 44.0 & 29.0 & -- & -- & -- & -- & -- \\
        O2C-Nav~\cite{O2CNav2026} & Gemini-2.5-Pro & O & 5.8 & 65.0 & $49.3\!\pm\!2.1$ & 30.9 & -- & -- & -- & -- & -- \\
        AgenticNav~\cite{AgenticNav2026} & GPT-5.5 & O & 5.2 & 65.0 & 55.0 & 48.4 & -- & -- & -- & -- & -- \\
        MIP (primitive actions)~\cite{Zhou2026EmbodiedAgents} & Claude Opus 5 & O & 4.8 & 78.3 & $70.7\!\pm\!3.5$ & 55.2 & -- & -- & -- & -- & -- \\
        Astra agent~\cite{Dai2026AstraNav} & GPT-6-Astra & O & 3.0 & 80.7 & $75.7\!\pm\!1.5$ & 65.6 & -- & -- & -- & -- & -- \\
        \midrule
        \multicolumn{12}{@{}l}{\emph{Published results on their reported episode sets}} \\
        CA-Nav~\cite{CANav2024} & GPT-4 & F & 7.6 & 48.0 & 25.3 & 10.8 & F$_\text{E}$ & 10.4 & 19.0 & 6.0 & 13.5 \\
        GC-VLN~\cite{GCVLN2025} & DeepSeek-R1 & F & 7.3 & 41.8 & 33.6 & 16.3 & F$_\text{A}$ & 8.8 & 33.8 & 13.8 & -- \\
        HSGM~\cite{HSGM2026} & GPT-5 & F & 5.4 & 58.7 & 47.9 & 32.8 & R500$_\text{E}$ & 7.4 & 41.8 & 25.1 & 54.9 \\
        HarnessVLN~\cite{Chen2026HarnessVLN} & GPT-5.5 & F & 4.1 & 70.7 & 59.6 & 43.6 & US & 6.5 & 51.4 & 38.1 & 55.6 \\
        SpatialAnt~\cite{SpatialAnt2026} & GPT-5.1 & R100 & 4.4 & 76.0 & 66.0 & 54.4 & R195 & 5.3 & 50.8 & 35.6 & 65.4 \\
        Uni-LaViRA~\cite{Ding2026UniLaViRA} & Gemini-3.1-Pro / Qwen3.5-27B & U & 3.7 & 73.7 & $60.7\!\pm\!2.1$ & 47.7 & U & 6.5 & $51.3\!\pm\!2.3$ & 34.0 & 53.7 \\
        HAM-VLN~\cite{HAMVLN2026} & Gemini-3.1-Pro / Qwen3.6-35B & U & 3.9 & 78.7 & $61.0\!\pm\!1.7$ & 48.1 & U & 6.3 & $52.7\!\pm\!1.5$ & 35.7 & 54.3 \\
        NavProbe~\cite{Liu2026NavProbe} & GPT-5.5 & U & 3.5 & 78.0 & 71.7 & 55.8 & U & 5.4 & 55.3 & 38.6 & 53.9 \\
        \midrule
        \multicolumn{12}{@{}l}{\emph{Our evaluations with GPT-6.1 Sol (three-run means, with SR shown as mean $\pm$ sample standard deviation)}} \\
        CA-Nav~\cite{CANav2024} & GPT-6.1 Sol & O & 7.6 & 51.7 & $29.7\!\pm\!0.6$ & 11.5 & -- & -- & -- & -- & -- \\
        LaViRA~\cite{Ding2025LaViRA} & GPT-6.1 Sol / Qwen2.5-VL-32B & O & 5.8 & 37.3 & $33.7\!\pm\!1.5$ & 29.9 & -- & -- & -- & -- & -- \\
        Uni-LaViRA~\cite{Ding2026UniLaViRA} & GPT-6.1 Sol / Qwen3.5-27B & O & 3.9 & 79.3 & $69.3\!\pm\!2.1$ & 51.6 & -- & -- & -- & -- & -- \\
        HarnessVLN~\cite{Chen2026HarnessVLN} & GPT-6.1 Sol & O & 3.8 & 80.3 & $71.7\!\pm\!1.2$ & 52.5 & -- & -- & -- & -- & -- \\
        MIP (primitive actions)~\cite{Zhou2026EmbodiedAgents} & GPT-6.1 Sol & O & 5.4 & 69.3 & $61.3\!\pm\!3.2$ & 52.8 & -- & -- & -- & -- & -- \\
        \textbf{LoopVLN (Ours)} & GPT-6.1 Sol & O & \textbf{3.4} & \textbf{84.7} & $\boldsymbol{77.7\!\pm\!0.6}$ & \textbf{60.3} & U & \textbf{3.7} & $\boldsymbol{72.3\!\pm\!5.1}$ & \textbf{50.6} & \textbf{64.4} \\
        \textbf{LoopVLN (Ours)} & GPT-6.1 Sol & U & \textbf{3.0} & \textbf{85.0} & $\boldsymbol{73.7\!\pm\!1.5}$ & \textbf{56.6} & -- & -- & -- & -- & -- \\
        \bottomrule
    \end{tabular}
\par
\endgroup
\end{minipage}
]

\par\null

\clearpage
\twocolumn[
\begin{minipage}{\textwidth}
\begingroup
    \centering
    \captionsetup{hypcap=false}
    \captionof{table}{\textbf{Complete comparison with learning-based methods.} R2R-CE uses the full 1,839-episode val-unseen split, and LoopVLN and S1-only use the same stratified 1,000-episode English RxR-CE subset. FT data: scenes / trajectories, $s$: step or clip samples, $+$: additional data, and $\ast$: 9.6k base R2R trajectories with local-subgoal and DAgger augmentation (2.26M training entries). Bold identifies LoopVLN entries, not column-wise best scores. Protocols and sensing configurations are detailed in \cref{sec:supp_protocol}.}
    \label{tab:supp_trained_results_full}
    \footnotesize
    \setlength{\tabcolsep}{2.3pt}
    \begin{tabular}{@{}llccrrrrrrrr@{}}
        \toprule
        & & & & \multicolumn{4}{c}{R2R-CE val-unseen} & \multicolumn{4}{c}{RxR-CE val-unseen} \\
        \cmidrule(lr){5-8}\cmidrule(l){9-12}
        Method & Model & \shortstack{FT data\\scenes / traj.} & RxR train & NE$\downarrow$ & OSR$\uparrow$ & SR$\uparrow$ & SPL$\uparrow$ & NE$\downarrow$ & SR$\uparrow$ & SPL$\uparrow$ & nDTW$\uparrow$ \\
        \midrule
        \multicolumn{12}{@{}l}{\emph{Panoramic waypoint models}} \\
        CMA~\cite{Hong2022CWP} & -- & -- / -- & \checkmark & 6.2 & 52.0 & 41.0 & 36.0 & 8.8 & 26.6 & 22.2 & 47.1 \\
        VLN$\circlearrowright$BERT~\cite{Hong2022CWP} & -- & -- / -- & \checkmark & 5.7 & 53.0 & 44.0 & 39.0 & 9.0 & 27.1 & 22.7 & 46.7 \\
        Reborn~\cite{An2022Reborn} & -- & -- / -- & \checkmark & 5.4 & 57.0 & 50.0 & 46.0 & 6.0 & 48.6 & 42.1 & 63.4 \\
        ETPNav~\cite{An2023ETPNav} & -- & -- / -- & \checkmark & 4.7 & 65.0 & 57.0 & 49.0 & 5.6 & 54.8 & 44.9 & 61.9 \\
        HNR~\cite{Wang2024HNR} & -- & -- / -- & \checkmark & 4.4 & 67.0 & 61.0 & 51.0 & 5.5 & 56.4 & 46.7 & 63.6 \\
        \midrule
        \multicolumn{12}{@{}l}{\emph{Single-view video-language models}} \\
        Uni-NaVid~\cite{UniNaVid2024} & 7B & 861 / 3.6M$^{s}$ & \checkmark & 5.6 & 53.3 & 47.0 & 42.7 & 6.2 & 48.7 & 40.9 & -- \\
        NaVILA~\cite{NaVILA2024} & 8B & -- / -- & \checkmark & 5.2 & 62.5 & 54.0 & 49.0 & 6.8 & 49.3 & 44.0 & 58.8 \\
        StreamVLN~\cite{StreamVLN2025} & 7B & 760 / 990k$^{s}$ & \checkmark & 4.9 & 63.6 & 56.4 & 50.2 & 5.7 & 54.4 & 45.4 & 63.7 \\
        NavFoM (single view)~\cite{NavFoM2025} & 7B & -- / 8.02M$^{s}$ & \checkmark & 5.0 & 64.9 & 56.2 & 51.2 & 5.5 & 57.4 & 49.4 & 60.2 \\
        JanusVLN (+data)~\cite{JanusVLN2025} & 7B & -- / 169k$^{+}$ & \checkmark & 4.8 & 65.2 & 60.5 & 56.8 & 6.1 & 56.2 & 47.5 & 62.1 \\
        Efficient-VLN~\cite{EfficientVLN2025} & 3B & -- / 196k & \checkmark & 4.2 & 73.7 & 64.2 & 55.9 & 3.9 & 67.0 & 54.3 & 68.4 \\
        DualVLN~\cite{DualVLN2025} & 7B & -- / -- & \checkmark & 4.1 & 70.7 & 64.3 & 58.5 & 4.6 & 61.4 & 51.8 & 70.0 \\
        CorrectNav~\cite{CorrectNav2025} & 7B & -- / 2.1M$^{s+}$ & \checkmark & 4.2 & 67.5 & 65.1 & 62.3 & 4.1 & 69.3 & 63.3 & 75.2 \\
        AwareVLN~\cite{AwareVLN2026} & 8B & -- / -- & \checkmark & 4.0 & 73.5 & 65.4 & 55.1 & 4.0 & 67.6 & 56.1 & 65.7 \\
        Qwen-RobotNav-8B~\cite{QwenRobotNav2026} & 8B & -- / 15.6M$^{s}$ & \checkmark & 4.4 & 72.7 & 65.7 & 59.6 & 4.2 & 73.4 & 63.5 & 69.9 \\
        LightNav-0~\cite{Wang2026LightNav} & 4B & 2k+ / -- & \checkmark & 3.9 & 73.7 & 68.5 & 62.8 & 3.7 & 73.6 & 64.5 & 67.4 \\
        GroundingVLN~\cite{GroundingVLN2026} & 4B & -- / 21k & \checkmark & 3.7 & 74.8 & 69.9 & 64.1 & 3.5 & 75.1 & 62.0 & 75.3 \\
        \midrule
        \multicolumn{12}{@{}l}{\emph{Video-language models with panoramic or multi-view RGB}} \\
        NavFoM (four views)~\cite{NavFoM2025} & 7B & -- / 8.02M$^{s}$ & \checkmark & 4.6 & 72.1 & 61.7 & 55.3 & 4.7 & 64.4 & 56.2 & 65.8 \\
        ABot-N0~\cite{ABotN02026} & 4B & 7,802 / 16.9M$^{s}$ & \checkmark & 3.8 & 70.8 & 66.4 & 63.9 & 3.8 & 69.3 & 60.0 & -- \\
        OmniNav~\cite{OmniNav2025} & 3B & -- / -- & \checkmark & 3.7 & 74.6 & 69.5 & 66.1 & 3.8 & 73.6 & 62.0 & -- \\
        Qwen-RobotNav-8B~\cite{QwenRobotNav2026} & 8B & -- / 15.6M$^{s}$ & \checkmark & 3.5 & 78.5 & 72.1 & 66.6 & 3.6 & 76.5 & 65.7 & 72.5 \\
        \midrule
        \multicolumn{12}{@{}l}{\emph{Trained without RxR-CE data}} \\
        NaVid~\cite{Zhang2024NaVid} & 7B & 61 / 10.8k$^{+}$ & $\times$ & 5.5 & 49.1 & 37.4 & 35.9 & 8.4 & 23.8 & 21.2 & -- \\
        MonoDream~\cite{MonoDream2025} & 2B & -- / -- & $\times$ & -- & -- & -- & -- & 8.6 & 25.1 & 21.6 & -- \\
        Progress-Think~\cite{ProgressThink2026} & 2B+2B & -- / -- & $\times$ & -- & -- & -- & -- & 8.3 & 27.5 & 22.7 & -- \\
        NaVILA~\cite{NaVILA2024} & 8B & -- / -- & $\times$ & -- & -- & -- & -- & 8.8 & 34.3 & 28.2 & -- \\
        AwareVLN~\cite{AwareVLN2026} & 8B & -- / -- & $\times$ & -- & -- & -- & -- & 7.2 & 39.8 & 36.0 & -- \\
        GroundingVLN~\cite{GroundingVLN2026} & 4B & -- / -- & $\times$ & -- & -- & -- & -- & 5.2 & 59.9 & 48.2 & -- \\
        \midrule
        LoopVLN (S1 only) & 4B & 55 / 9.6k$^{+\ast}$ & $\times$ & 5.2 & 48.6 & 44.8 & 42.1 & 7.7 & 35.2 & 30.8 & 53.2 \\
        \textbf{LoopVLN (Ours)} & GPT-6.1 Sol+4B & 55 / 9.6k$^{+\ast}$ & $\times$ & \textbf{3.4} & \textbf{81.7} & \textbf{74.3} & \textbf{58.0} & \textbf{3.6} & \textbf{72.1} & \textbf{48.5} & \textbf{59.5} \\
        \bottomrule
    \end{tabular}
\par
\endgroup
\end{minipage}
]

\par\null

\end{document}